\documentclass[11pt]{article}
\usepackage[preprint]{acl}
\usepackage{times}
\usepackage{latexsym}
\usepackage[T1]{fontenc}
\usepackage[utf8]{inputenc}
\usepackage{microtype}
\IfFileExists{inconsolata.sty}{\usepackage{inconsolata}}{}
\usepackage{graphicx}
\usepackage{amsmath,amssymb,amsthm}
\usepackage{booktabs,tabularx,array,multirow}
\usepackage{colortbl}
\usepackage{xspace}
\usepackage{enumitem}
\usepackage{listings}
\usepackage{tcolorbox}
\tcbuselibrary{breakable,skins}
\usepackage[capitalise,nameinlink]{cleveref}

\definecolor{mutedgray}{gray}{0.45}
\definecolor{downred}{HTML}{C0392B}

\definecolor{TblNavy}{HTML}{234963}
\definecolor{TblHeader}{HTML}{E7F0F6}
\definecolor{TblSection}{HTML}{F1F5F8}
\definecolor{TblTeal}{HTML}{17685D}
\definecolor{TblTealPale}{HTML}{E0F0EB}
\newcommand{\headrow}{\rowcolor{TblHeader}}
\newcommand{\oursrow}{\rowcolor{TblTealPale}}
\newcommand{\secrow}{\rowcolor{TblSection}}
\newcommand{\THead}[1]{\textcolor{TblNavy}{\bfseries\boldmath #1}}
\newcommand{\TSec}[1]{\textcolor{TblNavy}{\bfseries #1}}
\newcommand{\TKey}[1]{\textcolor{TblTeal}{\bfseries #1}}
\newcommand{\tgroup}[2]{\secrow\multicolumn{#1}{l}{\TSec{#2}}\\}
\newcommand{\tabsetup}[1][1.22]{\setlength{\aboverulesep}{0pt}\setlength{\belowrulesep}{0pt}%
  \renewcommand{\arraystretch}{#1}}
\newcommand{\meanstd}[2]{\shortstack[c]{\rule{0pt}{7.5pt}#1\\[-1pt]{\scriptsize$\pm$\,#2\rule[-1pt]{0pt}{1pt}}}}
\newcolumntype{Y}{>{\raggedright\arraybackslash}X}

\definecolor{figheadfill}{HTML}{F1F6E4}
\definecolor{figheadtext}{HTML}{3F472D}
\definecolor{figupcolor}{HTML}{6F7D50}
\newcommand{\figheadrow}{\rowcolor{figheadfill}}
\newcommand{\FHead}[1]{\textcolor{figheadtext}{\bfseries\boldmath #1}}
\newcommand{\figup}[1]{_{\textcolor{figupcolor}{\uparrow\mathrm{#1}}}}
\newcommand{\reddown}[1]{_{\textcolor{downred}{\downarrow\mathrm{#1}}}}
\newcommand{\nochange}[1]{_{\textcolor{mutedgray}{\pm\mathrm{#1}}}}
\newlength{\figpanelw}
\newlength{\figpanelh}

\newcommand{\btracename}{BoundaryTrace}
\newcommand{\lookagainname}{LookAgain}
\newcommand{\btrace}{\btracename\xspace}
\newcommand{\lookagaincua}{\lookagainname-CUA\xspace}
\newcommand{\lookagain}{\lookagainname\xspace}
\newcommand{\baseagent}{Base\xspace}
\newcommand{\originsft}{Origin-SFT\xspace}
\newcommand{\btracesft}{\btracename-SFT\xspace}
\newcommand{\taskrl}{Task-RL\xspace}
\newcommand{\costrl}{Cost-RL\xspace}
\newcommand{\qwenmodel}{Qwen3.5-27B\xspace}
\newcommand{\opencuamodel}{OpenCUA-32B\xspace}
\newcommand{\evocuamodel}{EvoCUA-32B\xspace}
\newcommand{\uitarsmodel}{UI-TARS-7B\xspace}
\newcommand{\constructionmodel}{GPT-5.6-Sol\xspace}
\newcommand{\renderingmodel}{GPT-5.6-Luna\xspace}
\newcommand{\agentnet}{AgentNet\xspace}
\newcommand{\cuagym}{CUA-Gym\xspace}
\newcommand{\osworld}{OSWorld\xspace}
\newcommand{\osworldhuman}{OSWorld-Human\xspace}
\newcommand{\boundaryverifier}{Boundary Verifier\xspace}
\newcommand{\spanproposer}{Span Proposer\xspace}
\newcommand{\evidenceadjudicator}{Evidence Adjudicator\xspace}
\newcommand{\planrenderer}{Plan Renderer\xspace}
\newcommand{\pverifier}{P1\xspace}
\newcommand{\pproposer}{P2\xspace}
\newcommand{\padjudicator}{P3\xspace}
\newcommand{\prenderer}{P4\xspace}
\newcommand{\E}{\mathbb{E}}
\newcommand{\Mmax}{M_{\max}}
\newcommand{\Lmax}{L_{\max}}
\newcommand{\Tmax}{T_{\max}}
\newcommand{\Pmax}{P_{\max}}
\newcommand{\Tin}{T_{\mathrm{in}}}
\newcommand{\Tout}{T_{\mathrm{out}}}
\newcommand{\taus}{\tau_{\mathrm{s}}}
\newcommand{\SR}{\mathrm{SR}}
\newcommand{\QR}{\mathrm{QR}}
\newcommand{\Rfull}{R}
\newcommand{\Rtask}{\Rfull_{\mathrm{task}}}
\newcommand{\Rcall}{\Rfull_{\mathrm{call}}}
\newcommand{\Rdispatch}{\Rfull_{\mathrm{dispatch}}}

\theoremstyle{plain}
\newtheorem{proposition}{Proposition}
\theoremstyle{definition}
\newtheorem{definition}{Definition}

\crefformat{section}{\S#2#1#3}
\Crefformat{section}{\S#2#1#3}
\crefrangeformat{section}{\S\S#3#1#4--#5#2#6}
\crefmultiformat{section}{\S\S#2#1#3}{ and~#2#1#3}{, #2#1#3}{ and~#2#1#3}
\crefname{appendix}{Appendix}{Appendices}
\crefname{equation}{Eq.}{Eqs.}
\Crefname{equation}{Eq.}{Eqs.}
\crefname{proposition}{Proposition}{Propositions}
\crefname{definition}{Definition}{Definitions}
\crefname{figure}{Figure}{Figures}
\crefname{table}{Table}{Tables}

\tcbset{paperprompt/.style={enhanced, breakable, colback=white,
  colframe=TblNavy!60, colbacktitle=TblHeader, coltitle=TblNavy,
  fonttitle=\small\bfseries, boxrule=0.5pt, titlerule=0.4pt, arc=1.5pt,
  left=5pt, right=5pt, top=4pt, bottom=4pt, toptitle=2pt, bottomtitle=2pt,
  fontupper=\small,
  before={\par\addvspace{8pt}\noindent}, after={\par\addvspace{10pt}},
  before upper={\setlength{\parskip}{3pt}}}}
\newtcolorbox[auto counter, crefname={Prompt}{Prompts}]{promptpanel}[2]{%
  paperprompt, title={Prompt~\thetcbcounter: #1}, label={#2}}
\lstdefinestyle{promptcode}{basicstyle=\ttfamily\fontsize{7}{8.4}\selectfont,
  breaklines=true, breakatwhitespace=true, columns=fullflexible,
  keepspaces=true, showstringspaces=false, upquote=true, tabsize=4,
  breakindent=0pt, backgroundcolor=\color{TblSection},
  frame=single, framerule=0pt, framesep=0pt, xleftmargin=3pt, xrightmargin=3pt,
  framexleftmargin=3pt, framexrightmargin=3pt, framextopmargin=2pt,
  framexbottommargin=2pt, aboveskip=3pt, belowskip=3pt}
\newcommand{\promptsec}[1]{\par\addvspace{2pt}%
  {\raggedright\color{TblNavy}\bfseries #1\par}\nobreak}
\newcommand{\promptomit}{{\color{mutedgray}[\,\dots\,]}}
\newcommand{\promptnote}[1]{\par{\raggedright\color{mutedgray}[\,#1\,]\par}}
\newlist{promptitems}{itemize}{1}
\setlist[promptitems]{label={\color{TblNavy}\textbullet}, leftmargin=1.1em,
  labelsep=0.45em, nosep, itemsep=1.5pt}
\newlist{promptsteps}{enumerate}{1}
\setlist[promptsteps]{label={\color{TblNavy}\arabic*.}, leftmargin=1.3em,
  labelsep=0.4em, nosep, itemsep=1.5pt}

\title{When to Look Again: Learning Observation Boundaries\\
       for Efficient Computer-Use Agents}

\author{
  \textbf{Kejing Xia \quad Zhenbang Du \quad Shenglong Yao \quad Lucheng Fu \quad Hui Shen} \\
  \textbf{Xutao Ma \quad Lixuan Wei \quad Mingzhe Li \quad Xiangchi Yuan \quad Dachuan Shi} \\
  \textbf{Qirui Jin \quad B.~Aditya Prakash \quad Wenke Lee \quad Renqian Luo}
}

\begin{document}
\maketitle

\begin{abstract}
Computer-use agents (CUAs) often execute one GUI operation per model call, repeatedly processing a new screenshot and a growing interaction history.
However, a single observation can suffice to plan several consecutive operations.
For example, an agent can click a visible search field, type a known query, and press Enter in a single response without observing again.
An agent must therefore decide when it can continue acting and when it needs to look again, a decision we formulate as \textbf{learning observation boundaries}.
Existing training GUI trajectories do not indicate which operations can be grouped, and simply merging adjacent steps may force the agent to act before receiving the feedback it needs.
To address this, we introduce \textbf{\btrace}, which converts single-operation demonstrations into multi-operation supervision, using step-traced evidence to identify which operations can be grouped without a new observation and recording why each chunk ends.
The target model rewrites these chunks in its own style and is fine-tuned on the rewrites to learn when to observe again.
We then refine this policy through cost-aware reinforcement learning in interactive rollouts, with a reward that encourages fewer model calls while charging for every tool dispatch.
On \osworld, the resulting \textbf{\lookagaincua} raises strict task success over the base model from 48.2\% to 55.0\% while making 31\% fewer model calls at 46\% lower inference cost.
\end{abstract}

\section{Introduction}
\label{sec:intro}

\begin{figure*}[t]
\centering
\includegraphics[width=\textwidth]{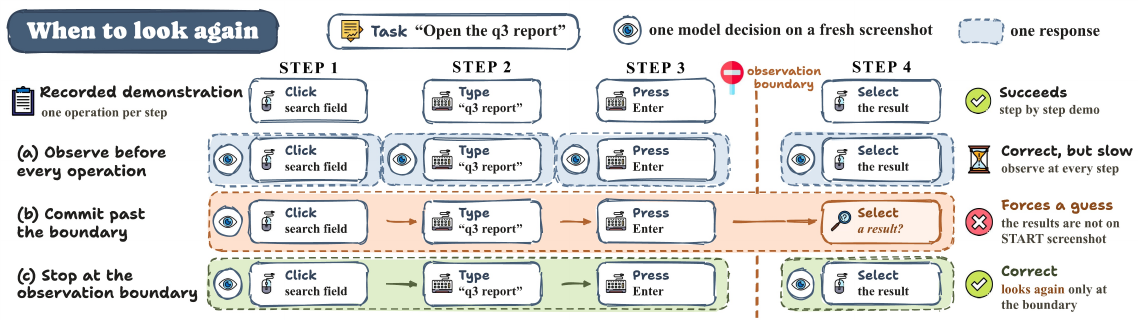}
\vspace{-2em}

\caption{
Observation boundaries in the GUI search task ``Open the q3 report.'' (a) Observing before every operation is reliable but redundant. (b) Selecting a result before viewing the results page requires guessing. (c) Grouping the search operations and observing before selection completes the task in two model calls.
}
\vspace{-10pt}
\label{fig:concept}
\end{figure*}

\begin{figure*}[t]
\centering
\setlength{\figpanelw}{0.285\textwidth}%
\setlength{\figpanelh}{0.90\figpanelw}%
\begin{minipage}[t]{0.405\textwidth}
\vspace{0pt}\centering
\makebox[\linewidth]{\small\textbf{(a) Multi-operation calls are rare}}\par\vspace{3pt}
\vspace*{0.02\figpanelh}%
\resizebox*{\linewidth}{0.735\figpanelh}{%
\tabsetup[1.26]%
\setlength{\tabcolsep}{4pt}%
\begin{tabular}{llccc}
\toprule
\figheadrow \FHead{Agent} & \FHead{Prompt} & \FHead{$\SR$ (\%)} & \FHead{Ops/call} & \FHead{Chunk (\%)} \\
\midrule
\multirow{2}{*}{\qwenmodel} & Original & $46.0$ & $1.03$ & $2.43$ \\
 & \cellcolor{gray!10}Guided & \cellcolor{gray!10}$48.0\figup{2.0}$ & \cellcolor{gray!10}$1.05\figup{0.02}$ & \cellcolor{gray!10}$5.19\figup{2.76}$ \\
\midrule
\multirow{2}{*}{\opencuamodel} & Original & $24.0$ & $1.01$ & $2.91$ \\
 & \cellcolor{gray!10}Guided & \cellcolor{gray!10}$24.0\nochange{0.0}$ & \cellcolor{gray!10}$1.04\figup{0.02}$ & \cellcolor{gray!10}$3.86\figup{0.95}$ \\
\midrule
\multirow{2}{*}{\evocuamodel} & Original & $50.0$ & $1.06$ & $6.06$ \\
 & \cellcolor{gray!10}Guided & \cellcolor{gray!10}$34.0\reddown{16.0}$ & \cellcolor{gray!10}$1.07\figup{0.02}$ & \cellcolor{gray!10}$7.27\figup{1.21}$ \\
\bottomrule
\end{tabular}}
\end{minipage}\hfill
\begin{minipage}[t]{\figpanelw}
\vspace{0pt}\centering
\makebox[\linewidth]{\small\textbf{\quad (b) Input grows with model calls}}\par\vspace{3pt}
\includegraphics[width=\linewidth]{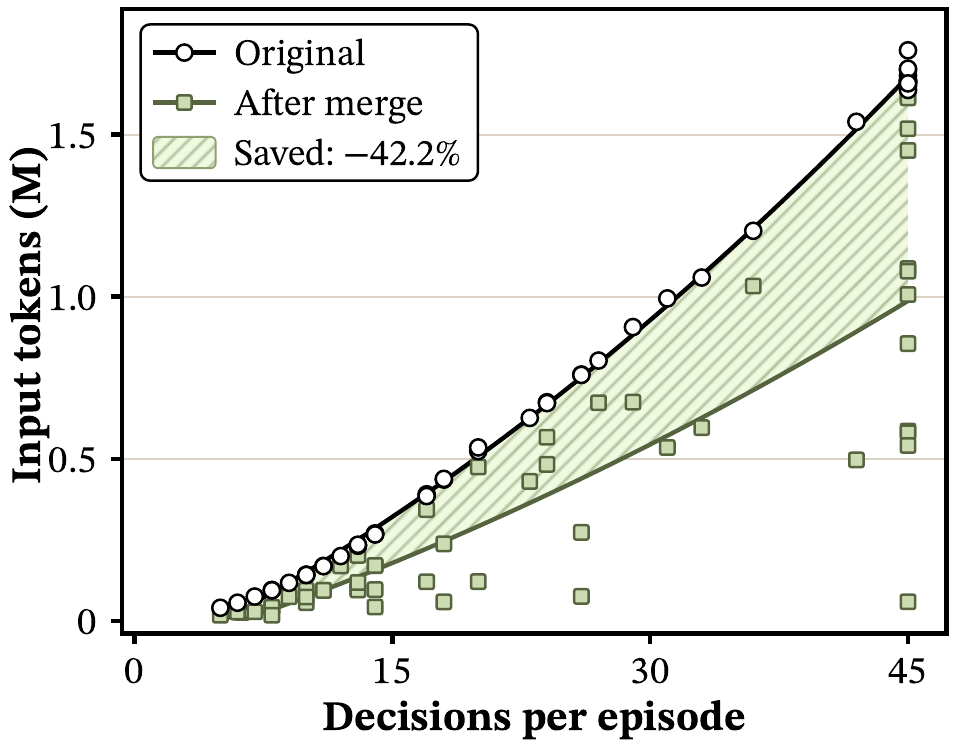}
\end{minipage}\hfill
\begin{minipage}[t]{\figpanelw}
\vspace{0pt}\centering
\makebox[\linewidth]{\small\textbf{\quad (c) Removable boundaries}}\par\vspace{3pt}
\includegraphics[width=\linewidth]{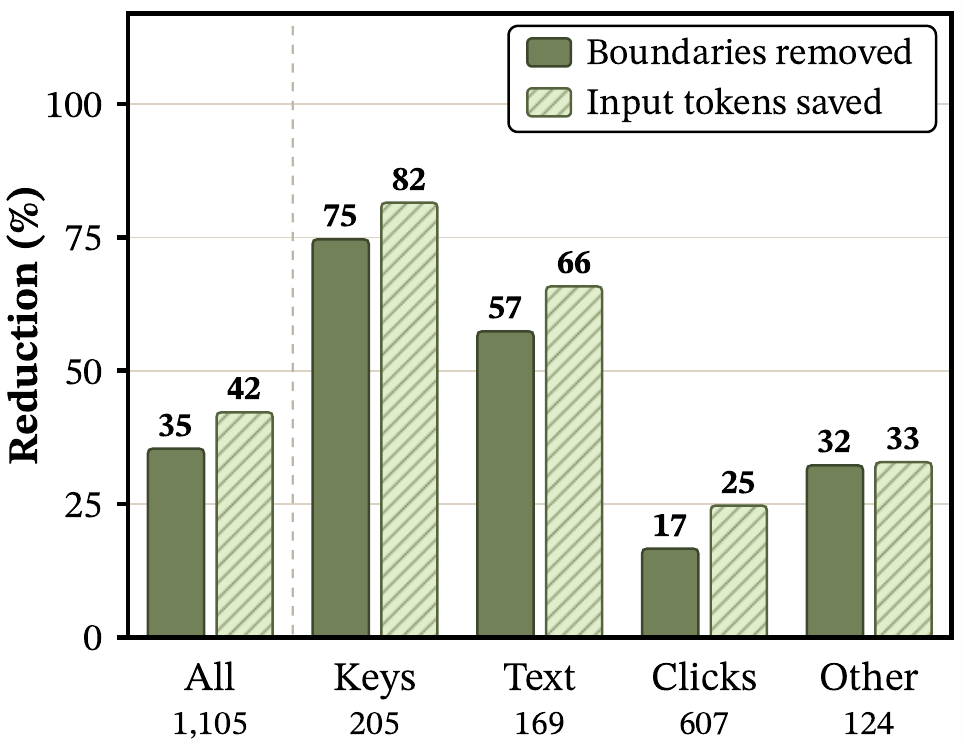}
\end{minipage}
\vspace{-1em}
\caption{Motivation study on a 50-task \osworld subset.
(a)~Strict success, complete operations per call, and chunk ratio of three agents with their original prompts and with the guided prompt.
(b)~Cumulative input tokens versus model calls for \qwenmodel before and after offline boundary removal.
(c)~Removable-boundary fractions and potential input-token reductions, grouped by the operation following each boundary.}
\label{fig:motivation}
\end{figure*}

Computer-use agents (CUAs) carry out natural-language instructions by interacting with graphical user interfaces (GUIs) through mouse and keyboard actions \citep{xie2024osworld,qin2025uitars,wang2025opencua,lu2026qwencua}.
At each model call (one decision of the agent), a screenshot-based CUA uses the instruction, interaction history, and current screenshot to generate GUI operations for an executor to carry out before the next observation.
Running this loop one operation per call is costly: every operation requires its own new screenshot and model call, and because each call reprocesses the growing interaction history, cumulative input grows superlinearly with the number of calls (\cref{fig:motivation}(b)).
Although the interaction loop allows multiple operations per call, the open-weight agents we examine rarely use this capability.
On a subset of 50 \osworld tasks, \qwenmodel \citep{qwen35}, \opencuamodel \citep{wang2025opencua}, and \evocuamodel \citep{xue2026evocua} execute multiple operations in only 2.43\%, 2.91\%, and 6.06\% of their calls under their original prompts, and these rates remain low even when they are explicitly prompted to execute several operations per response (\cref{fig:motivation}(a)).

However, not every GUI operation requires a new screenshot.
An agent can continue acting when its next operation is already determined by the task and the information it has observed.
For example, in the search task in \cref{fig:concept}, the initial screenshot and task instruction determine three operations: clicking the visible search field, typing the report name, and pressing Enter.
The agent can issue all three operations in one response, then observe the search results before deciding which one to select.
An \emph{observation boundary} occurs when the agent ends a response and receives a new screenshot.
A boundary can be removed when the operations after it are already determined by information available at the start of the response.
In the same 50 \qwenmodel trajectories, 35.4\% of eligible observation boundaries meet this criterion, and removing them without changing the executed operations would reduce model calls by 32.7\% and input tokens by 42.2\%.

Realizing these potential savings requires learning which observation boundaries can be removed.
Existing computer-use datasets, such as \agentnet \citep{wang2025opencua}, record one operation per step and do not indicate which operations could have been decided from an earlier screenshot.
Simply merging adjacent successful steps is unreliable: in \cref{fig:concept}(b), merging the result-selection step with the preceding search operations would force the agent to choose a result before seeing the results page.
Reliable supervision must therefore justify each operation in a multi-operation chunk with information available when the chunk starts, and record why the chunk ends.

To build such supervision, we introduce \btrace, an evidence-grounded observation-boundary construction pipeline that converts single-operation demonstrations into multi-operation chunk targets.
\btrace groups consecutive operations only when information available before execution justifies them, and records why each chunk ends.
Each operation is linked to its supporting evidence and to the source of that evidence, either a demonstration step or the task instruction.
This \emph{step-traced} evidence lets programmatic checks reject claims that cite screenshots unavailable to the agent.

The \btrace chunks specify which operations to execute and where to stop, but their reasoning style comes from the construction models rather than the target model.
Moreover, training a capable agent on another model's demonstrations can impair its existing skills. For example, one epoch on \agentnet reduces the \osworld success rate of \uitarsmodel from 26.3\% to about 10\% \citep{jung2026procuasft}.
We therefore let the target model rewrite each chunk in its own style and format while preserving the demonstrated operations and the reason for stopping.
Supervised fine-tuning (SFT) on these rewrites yields \btracesft, which is trained to decide when to continue within a response and when to stop for a new observation.

While this supervision teaches the agent where to place observation boundaries, it does not expose the agent to the consequences of its own boundary decisions.
We therefore refine \btracesft through interactive reinforcement learning (RL) to obtain \lookagaincua (hereafter \lookagain).
Task rewards alone, however, do not distinguish between equally successful trajectories that require different numbers of observations.
We address this with a cost-aware reward that penalizes model calls and tool dispatches, with both penalties weighted by the task score.
The call penalty favors removing redundant observations, the dispatch penalty discourages padding responses with unnecessary operations, and the score weighting discourages sacrificing task success merely to save calls.

In summary, our contributions are as follows:
\begin{enumerate}[leftmargin=*,itemsep=1pt,topsep=2pt]
  \item \textbf{Evidence-grounded observation-boundary supervision.}
  We formulate observation-boundary learning through pre-execution support and introduce \btrace, which constructs multi-operation supervision from single-operation demonstrations by justifying each removed boundary with step-traced evidence and recording why each chunk ends.

  \item \textbf{Learning when to observe again.}
  We use self-refined SFT to teach the target model when to continue acting within a response and refine this policy through cost-aware RL.
  The reward encourages fewer model calls while charging for every tool dispatch, with both terms weighted by the task score.

  \item \textbf{Observation-efficient computer-use agent.}
  On \osworld, \lookagaincua raises strict success over the base model from 48.20\% to 55.03\% while making 31.3\% fewer model calls at 45.9\% lower inference cost.
  Dispatches per task barely change, indicating that the savings come from fewer observations.

\end{enumerate}

\section{Related Work}
\label{sec:related}

\paragraph{Acting with adaptive observation.}
Deciding when to observe again has been studied in sequential decision-making.
For example, hierarchical policies and temporal abstractions allow agents to execute multiple actions between decisions \citep{sutton1999options,biedenkapp2021temporl}.
In robotics, action chunking has been explored through action-sequence prediction \citep{zhao2023act}, bidirectional decoding \citep{liu2024bid}, adaptive chunk lengths at inference time \citep{liang2026aac,xu2026knowing}, and reinforcement learning over chunked action spaces \citep{li2025qchunking}.
Another line of work studies when agents should obtain new observations, particularly when observations are costly \citep{heemels2012event,nam2021acnomdp,holt2023activeobserving,zhou2024timing}.
Closer to our setting, SPACE learns variable-length chunks for language agents using skills induced from successful trajectories in ALFWorld and ScienceWorld \citep{yang2026space}.
We instead construct boundary supervision from single-operation GUI demonstrations and justify each grouped operation with information available before execution.

\paragraph{Multi-action computer-use agents.}
Several CUAs execute multiple GUI operations per model call, and they differ in how they decide where a response ends.
The simplest strategies, such as fixed routines or operation caps, can reduce calls but do not explicitly account for when new observations are needed.
Programmatic approaches such as ActionEngine instead rely on reusable application knowledge to execute longer workflows with fewer model calls \citep{zhong2026actionengine}.
Other approaches allow batching when actions are independent of environment feedback \citep{zhou2026qwenui} or when runtime checks confirm that actions can proceed \citep{zhang2025ufo2}.
Action grouping can also emerge from task-reward RL under a limited budget of model calls \citep{wang2026cuagym}.
On the data side, \osworldhuman annotates which human actions can be grouped to measure execution efficiency \citep{abhyankar2025osworldhuman}, and OpenCUA aligns each demonstrated operation with the last visually distinct observation before it, although its agent typically executes one operation per call \citep{wang2025opencua}.
We instead train the agent to place its own observation boundaries, first from evidence-grounded supervision and then with cost-aware RL.

\section{Observation Boundaries}
\label{sec:boundary}

\subsection{Problem setting}
\label{sec:setting}
An agent solves a task $g$ in an environment that it observes only through screenshots.
At its $j$-th model call, the policy conditions on $I_j=(g,h_j,o_j)$, where $h_j$ is the retained history of earlier observations and actions, and $o_j$ is the current screenshot, which we call the \emph{START} of the response.
Each call generates one response containing reasoning followed by tool calls.
Let $U_j=(u_{j,1},\ldots,u_{j,K_j})$ denote the $K_j\ge0$ complete GUI operations actually executed from that response; we call $U_j$ a \emph{chunk}.
The executor runs these operations in order without returning intermediate observations to the policy.
After a nonterminal response, the agent receives a new screenshot for its next call, creating an \emph{observation boundary}.
Removing a boundary allows the operations on its two sides to be grouped into one response.
An operation is expressed as one or more tool calls. For example, a drag may consist of a mouse move followed by a drag tool call. Each tool call actually sent to the executor and the environment is a \emph{tool dispatch}, or \emph{dispatch} for short.
To measure efficiency, we count model calls $M$ and dispatches $L=\sum_j k_j$, where $k_j\ge K_j$ is the number of dispatches after call $j$.
Each episode is limited to $\Mmax$ model calls and $\Lmax$ dispatches.

\subsection{When can an agent keep acting?}
\label{sec:def}
Suppose the executor is about to run $u_{j,r}$, the $r$-th operation of a chunk.
The policy has seen nothing new since $o_j$, so the information it may rely on is
\begin{equation}
\begin{split}
\mathcal{E}_{j,r}={}&\mathcal{E}(I_j)\cup\bigl\{\text{justified deterministic}\\
&\quad\text{effects of }u_{j,1:r-1}\bigr\},
\end{split}
\label{eq:evidence}
\end{equation}
where $\mathcal{E}(I_j)$ contains the facts established by the task, the history, and START.
A deterministic effect is one that follows from the same information, such as the keyboard focus that a click gives to a text field visible at START.
By contrast, later screenshots and results that have not yet been displayed are not part of this evidence.
Every fact in $\mathcal{E}_{j,r}$ thus has a source available before $u_{j,r}$ executes: the task, a step in $h_j$, START, or an earlier operation of the chunk.
An operation has \emph{pre-execution support} when this evidence suffices to decide it, and an agent may continue acting only while its operations have such support.

\begin{definition}[Supported chunk]
\label{def:support}
A chunk $U_j$ is \emph{supported} at $I_j$ if, for every $r\le K_j$, the evidence $\mathcal{E}_{j,r}$ establishes that
(i)~$u_{j,r}$ serves the task, with its target, material values, and exact parameters justified by $\mathcal{E}_{j,r}$;
(ii)~the preconditions of $u_{j,r}$ hold when it executes after $u_{j,1:r-1}$;
(iii)~the decision to execute $u_{j,r}$, with exactly these arguments, would be the same under every plausible task-relevant outcome of $u_{j,1:r-1}$; and
(iv)~$u_{j,r}$ does not read, cover, replace, or discard an output of $u_{j,1:r-1}$ that the task still needs.
A chunk that ends by terminating the episode as a success must in addition establish from this evidence that the task is complete.
\end{definition}

Because the conditions are checked one position at a time, the supported prefixes of a continuation are nested, so the agent must place an \emph{observation boundary} before the first operation that violates any of (i)--(iv).
In \cref{fig:concept}, for example, the first three operations form a supported chunk, whereas selecting a result violates (i), because its target appears only in a later screenshot.
Condition~(iii) further separates support from mere executability: if clicking Save may or may not open a format dialog, pressing Enter next is executable in either case but appropriate in only one.

\subsection{Why are observation boundaries hard to learn?}
\label{sec:obstacles}

Two obstacles make observation boundaries hard to learn: hindsight supervision can rely on information unavailable to the policy, and task rewards do not directly favor fewer observations. These two obstacles motivate evidence-grounded supervision and cost-aware RL, respectively.

\paragraph{Supervision must not rely on future observations.}
If two states compatible with $I_j$ require incompatible next operations, no open-loop policy can act correctly in both, and extra reasoning cannot replace the missing observation (\cref{app:info}).
A successful demonstration alone therefore does not establish support.
Moreover, when a labeler chooses targets using future screens $o^+$, inputs that are indistinguishable at $I_j$ can receive different future-conditioned targets, and a student that sees only $I_j$ learns a mixture of them.
When the correct continuation depends on $o^+$, this information gap can make the student less successful than the labeler even if it continues as often.
This mixture of incompatible future-conditioned continuations illustrates the imitation gap that arises when learning from a privileged teacher \citep{weihs2021advisor,swamy2022unobserved}.
In contrast, if the target is a function of $I_j$, the cross-entropy optimum of an unrestricted student recovers it exactly.
Justifying each removed boundary from $I_j$ makes the supervision consistent with the information available to the student.

\paragraph{Task rewards do not directly favor fewer observations.}
If regrouping the same executed operations leaves the environment outcome unchanged, the task reward is unchanged (\cref{app:invariance}).
A finite budget of $\Mmax$ model calls can indirectly encourage batching when the budget would otherwise be exhausted, as observed in \cuagym \citep{wang2026cuagym}.
Below that limit, however, equally successful execution schedules receive the same task reward regardless of their call counts.
Learning efficient boundaries therefore requires an explicit signal that rewards merging operations into fewer responses, together with a charge on every dispatch so that the policy cannot collect this reward by padding its responses with unnecessary operations.

\section{Learning Observation Boundaries}
\label{sec:method}

\begin{figure*}[t]
\centering
\includegraphics[width=\textwidth]{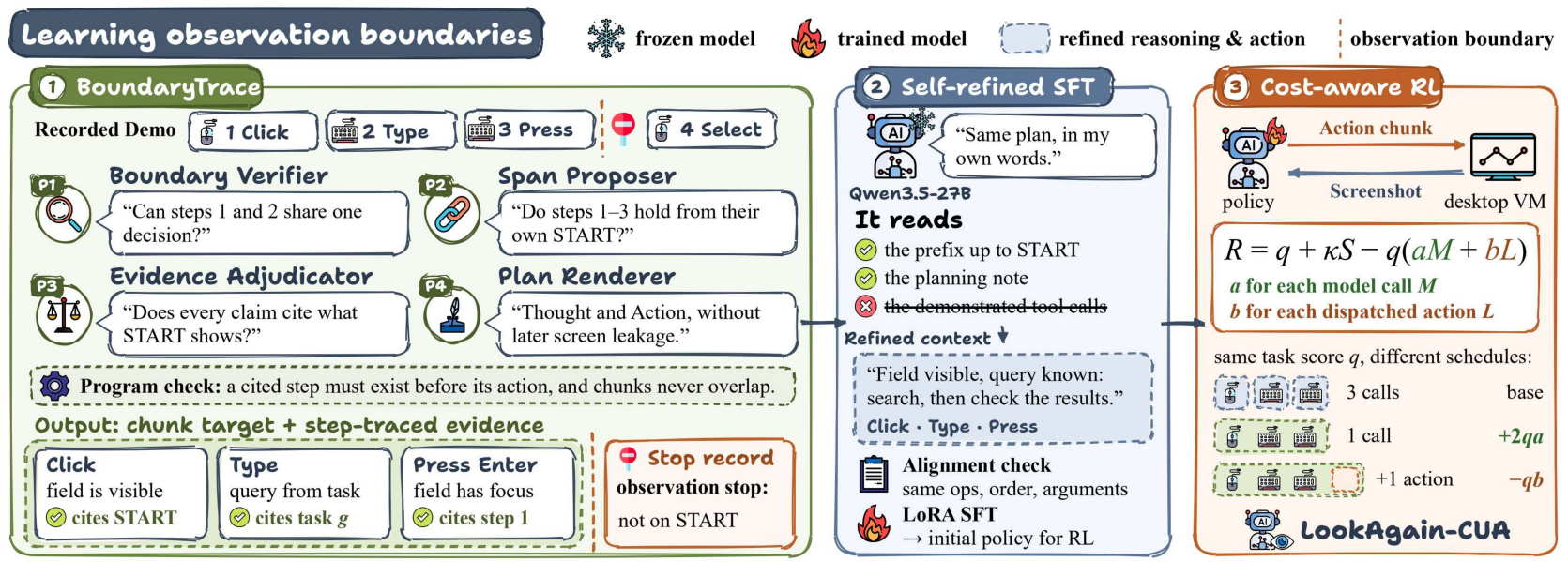}
\vspace{-2em}
\caption{Training pipeline, shown on the task of \cref{fig:concept}. (1)~\btrace converts a demonstration into a chunk target whose operations cite pre-execution evidence, plus a stop record. (2)~The target model rewrites the chunk for SFT without seeing the demonstrated tool calls. (3)~Cost-aware RL charges $qa$ per call and $qb$ per dispatch.}
\label{fig:method}
\end{figure*}

\Cref{fig:method} outlines the method and training pipeline.
\btrace first converts single-operation demonstrations into evidence-grounded chunk targets (\cref{sec:btrace}).
The target model then rewrites these targets for supervised fine-tuning (\cref{sec:sft}), after which cost-aware RL refines its boundary decisions in interaction (\cref{sec:rl}).

\subsection{\texorpdfstring{\btrace}{\btracename}: evidence-grounded boundary decisions from demonstrations}
\label{sec:btrace}
\btrace keeps the demonstrator's actions as recorded and changes only which observation boundaries remain.
Specifically, it parses completed demonstrations \citep{wang2025opencua} into a fixed action sequence, decides for every boundary between steps whether it can be removed, and compiles the result into chunk targets.
A boundary is removed only when a checkable justification exists.

\paragraph{Why a boundary can be removed.}
Every action inside a candidate chunk is bound to its own evidence claims, which establish conditions (i)--(iv) of \cref{def:support} for that action.
Each claim states one checkable fact and identifies both the operation it supports and its source: the START screenshot of the chunk's first step~$s$, a step completed before~$s$, or an earlier action in the chunk whose deterministic effect it uses. Facts given by the task carry no step index. These links trace each removed boundary to the screenshots and operations that justify it.
In the search example of \cref{fig:concept}, for instance, the claim that the search field is visible cites the START screenshot, the claim about the query text cites the task, and the claim that the field has keyboard focus when typing begins cites the click of step~1.
Selecting a result, by contrast, would need a fact from the screenshot after step~3, which no claim may cite.
For each boundary that the chunk removes, a \emph{transition proof} then explains why the next action needs no new observation.

\paragraph{Why a chunk should end.}
Every chunk closes with a \emph{stop record} explaining why it ends.
In an observation stop, for example, the next action needs a task-relevant fact that only a new screenshot can provide, such as a search result or an unknown dialog.
A chunk can also end with a supported termination or at the end of the demonstration.

\paragraph{Evidence constraints and verification.}
While building evidence, \btrace sees the whole demonstration: a later screenshot can reveal, for example, that a click opened a menu whose contents determined the next choice.
However, such evidence can only justify retaining a boundary, while removing one must be justified from START.
Programmatic checks enforce the permitted scope and temporal order of evidence citations by comparing each cited step with the chunk's START and the supported operation.
The \evidenceadjudicator separately assesses whether the cited evidence supports each claim.
Together, these checks are designed to filter out continuations that rely on unseen feedback.

\paragraph{Chunk target construction pipeline.}
Four language-model roles, each producing only natural language, work with a deterministic program to build the supervision (\cref{fig:method}).
First, the \boundaryverifier (\pverifier) assesses whether each boundary between adjacent eligible steps can be removed.
The \spanproposer (\pproposer) then proposes longer chunks and re-evaluates their support from each chunk's own START, because an approval made at one START does not carry over to a chunk that starts earlier.
Next, the \evidenceadjudicator (\padjudicator) accepts or rejects every candidate, claim by claim, after which the program checks every citation and selects a non-overlapping set of accepted chunks.
Finally, the \planrenderer (\prenderer) writes each target's Thought and Action from its evidence and stop record, without seeing any later screenshot, and a semantic guard checks the output.
\Cref{app:btrace} gives the full construction procedure, and \cref{tab:ledger} summarizes the resulting supervision.

\subsection{Self-refined SFT: learning when to look again with aligned supervision}
\label{sec:sft}
\btrace fixes the plan of each chunk: which operations it contains, in what order, and where the response ends.
Its text, however, is written by the \planrenderer, whose reasoning style may differ from that of the target model.
To reduce this stylistic mismatch, we ask the target model to rewrite the supervision while preserving each chunk's operations and stopping point.

We provide the target model, \qwenmodel \citep{qwen35}, with the trajectory prefix up to START and a planning note containing \btrace's Thought and Action, including the stopping rationale.
Without access to the demonstrated tool calls, the model then generates the reasoning and tool calls for the entire chunk in its own style.
An alignment check retains a rewrite only if it matches the demonstrated operations one to one, in the same order and with the same material arguments, such as typed text and keyboard inputs.
Finally, SFT on the retained rewrites yields \btracesft, which is trained to decide when to keep acting on the current screenshot and when to request the next one.

\subsection{Cost-aware RL: refining boundary decisions through interaction}
\label{sec:rl}
RL starts from \btracesft and refines its boundary decisions through interactive rollouts.
These rollouts expose the policy to states resulting from its own actions and to the consequences of acting with or without a new observation.
The reward is computed only from the task score and exact episode counts, so it can be verified.

\paragraph{Rewarding merges without unnecessary dispatches.}
Let $q\in[0,1]$ be the valid task score and $S=\mathbf{1}[q\ge\taus]$ indicate strict success.
For an episode with $M$ model calls and $L=\sum_j k_j$ dispatches, let $B=\sum_j\max(k_j-1,0)$ be the merge surplus, that is, the dispatches beyond the first in each response, and let $E$ be the number of calls that dispatch nothing.
The episode reward is
\begin{equation}
\Rfull=q+\kappa S+q\,a\,(B-E)-q\,(a+b)\,L,
\label{eq:reward}
\end{equation}
where $a,b>0$ and $\kappa S$ is a bonus for strict success, specified below.
The first efficiency term credits merging, while the second charges every dispatch. At a fixed task score, merging two nonempty responses leaves $L$ unchanged, raises $B$ by one, and increases the reward by $qa$. Appending an unnecessary dispatch to a nonempty response raises both $B$ and $L$ by one, lowering the reward by $qb$.
Subtracting $E$ ensures that a call that dispatches nothing incurs the same call charge $qa$ as any other call.

\paragraph{Equivalent call and dispatch costs.}
Every nonempty call contains one initial dispatch, so $L=(M-E)+B$, that is, $B-E=L-M$, and \cref{eq:reward} takes the equivalent form
\begin{equation}
\Rfull=q+\kappa S-q\,(aM+bL).
\label{eq:effective-prices}
\end{equation}
At a fixed task score $q$, each model call incurs a penalty of $qa$ and each dispatch a penalty of $qb$.
We therefore call $a$ the \emph{call price} and $b$ the \emph{dispatch price}.
Our implementation uses the equivalent form $\Rfull=q+\kappa S-q\,(\alpha M+\beta L)+q\,\gamma\,(B-E)$, with a call charge $\alpha$, a dispatch charge $\beta$, and a merge bonus $\gamma$. This form recovers \cref{eq:effective-prices} with $a=\alpha+\gamma$ and $b=\beta-\gamma$.
We set $a$ well above $b$, so that the reward mainly targets redundant observations.

\paragraph{Score weighting and success bonus.}
All efficiency terms are scaled by the score, much as length penalties for reasoning models are applied only to correct answers \citep{arora2025efficient,yuan2025shorten}.
A zero-score episode incurs no efficiency penalty, so stopping early does not improve its reward.
The success bonus equals the largest charge the caps allow, $\kappa=\Pmax=a\Mmax+b\Lmax$, so that every valid strict success outranks every valid failure.

\section{Experimental Setup}
\label{sec:setup}

\paragraph{Models and training setting.}
Except for the motivation study, all experiments use \qwenmodel \citep{qwen35}.
Supervised training uses LlamaFactory \citep{zheng2024llamafactory} with LoRA adapters \citep{hu2022lora}, and \btracesft is trained on the 34,291 self-refined targets of \cref{tab:ledger}.
RL uses GRPO \citep{shao2024deepseekmath} under the \cuagym training protocol \citep{wang2026cuagym}, implemented with verl \citep{sheng2025hybridflow}.
All RL runs share the same task-sampling protocol, group size, caps, and update budget.

\paragraph{Environments and evaluation.}
For RL, we sample \cuagym desktop tasks from a verified set whose environment setups and evaluators pass executable checks.
These tasks run in Ubuntu virtual machines.
Besides the caps $\Mmax$ and $\Lmax$, each model call is limited to $\Tmax$ output tokens.
We evaluate each system on the same fixed manifest of 361 \osworld tasks \citep{xie2024osworld}, which excludes only the eight tasks that require a Google Drive setup, under a shared execution protocol with temperature 0.6 and top-$p$ 0.95.
All metrics in the main experiments are arithmetic means across three evaluation runs per system.
\Cref{app:variability} reports their standard deviations and the confidence intervals.

\begin{table*}[t]
\centering\small
\setlength{\tabcolsep}{3.6pt}%
\tabsetup[1.15]
\begin{tabularx}{\textwidth}{Xl*{9}{c}}
\toprule
 & & \multicolumn{2}{c}{\THead{Accuracy}} & \multicolumn{4}{c}{\THead{Calls and execution}} & \multicolumn{2}{c}{\THead{Tokens (K)}} & \THead{Cost} \\
\cmidrule(lr){3-4}\cmidrule(lr){5-8}\cmidrule(lr){9-10}\cmidrule(l){11-11}\addlinespace[1.5pt]
\headrow \THead{SFT data} & \THead{RL} & \THead{$\SR$\,(\%)}\,$\uparrow$ & \THead{$\QR$\,(\%)}\,$\uparrow$ & \THead{Calls}\,$\downarrow$ & \THead{$\boldsymbol{L}$}\,$\downarrow$ & \THead{Chunk\,(\%)}\,$\uparrow$ & \THead{Ops/call}\,$\uparrow$ & \THead{In}\,$\downarrow$ & \THead{Out}\,$\downarrow$ & \THead{USD}\,$\downarrow$ \\
\midrule
\multirow{3}{*}{none} & none & 48.20 & 49.73 & 24.01 & 25.90 & 4.19 & 1.13 & 759.11 & 9.00 & 0.1621 \\
 & $\Rtask$ & 51.16 & 52.55 & 21.80 & 23.28 & 2.58 & 1.10 & 660.32 & 8.34 & 0.1418 \\
 & $\Rfull$ & 51.80 & 53.62 & 22.02 & 23.43 & 2.02 & 1.13 & 672.64 & 8.53 & 0.1445 \\
\midrule
\multirow{3}{*}{Original} & none & 43.95 & 45.14 & 20.20 & 21.80 & 4.71 & 1.12 & 615.32 & 8.70 & 0.1336 \\
 & $\Rtask$ & 50.60 & 52.19 & 19.95 & 21.52 & 2.78 & 1.14 & 582.74 & 8.25 & 0.1265 \\
 & $\Rfull$ & 48.94 & 50.60 & 19.07 & 20.42 & 2.55 & 1.15 & 547.95 & 7.79 & 0.1190 \\
\midrule
\multirow{3}{*}{\btrace} & none & 47.00 & 48.55 & 14.75 & 27.86 & 66.67 & 1.99 & 349.99 & 4.32 & 0.0750 \\
 & $\Rtask$ & 55.12 & 57.00 & 18.66 & 24.76 & 26.36 & 1.37 & 504.88 & 6.21 & 0.1082 \\
\oursrow & \TKey{$\boldsymbol{\Rfull}^{\star}$~(Ours)} & 55.03 & 57.37 & 16.49 & 25.00 & 39.74 & 1.63 & 405.12 & 5.54 & 0.0877 \\
\bottomrule
\end{tabularx}
\caption{Main \osworld results for \qwenmodel across three SFT initializations and three RL settings. All metrics are per-task means over three evaluation runs, and \cref{tab:variability} gives their standard deviations. $\star$ marks \lookagaincua.}
\label{tab:main}
\end{table*}

\paragraph{Compared systems.}
The main grid (\cref{tab:main}) crosses three initializations with three training conditions.
The initializations are \emph{\baseagent}; \emph{\originsft}, trained on the original single-operation \agentnet trajectories; and \emph{\btracesft}, trained on self-refined \btrace supervision.
Each is evaluated without RL, after task-reward RL ($\Rtask$), and after cost-aware RL (the full reward $\Rfull$).
The two RL runs from \baseagent are \emph{\taskrl} and \emph{\costrl}, and cost-aware RL from \btracesft yields \emph{\lookagain}.
Comparisons across initializations assess the effects of different supervision recipes, while comparisons within each initialization assess the effects of the RL objective under matched training settings.
Beyond the grid, we compare \lookagain with two training-free baselines built on \baseagent (\cref{app:baselines}) and evaluate \baseagent and \lookagain on WebArena-Verified \citep{hattami2025webarena} without further training (\cref{app:webarena}).

\paragraph{Self-refinement ablation.}
\Cref{tab:ablations} isolates the contribution of expressing \btrace supervision in the target model's own style: both conditions fine-tune the same base model on the same \btrace chunk plans.
The \emph{unrefined} condition pairs the Thought and Action generated by the \planrenderer with the demonstrated tool calls, whereas the \emph{self-refined} condition trains on the target model's rewrites, which preserve the same operations, their order and material arguments, and the chunk boundaries.

\begin{figure}[t]
\centering
\includegraphics[width=\columnwidth]{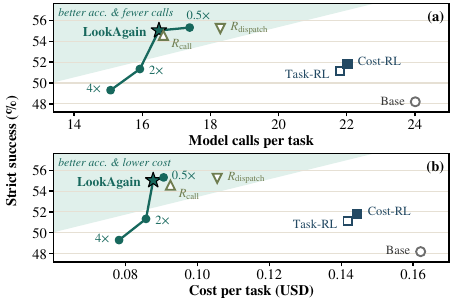}
\caption{Strict success against model calls (a) and inference cost (b) per task on \osworld. The curve traces cost-aware RL from \btracesft with both prices scaled by 0.5, 1 (\lookagaincua), 2, and 4; $\Rcall$ and $\Rdispatch$ are the partial rewards of \cref{tab:reward-ablation}. \baseagent, \taskrl, and \costrl use no \btrace supervision.}
\label{fig:frontier}
\end{figure}

\paragraph{Reward ablations.}
From \btracesft we also run RL with two partial rewards, each described by its call price and dispatch price $(a,b)$ in \cref{eq:effective-prices}.
$\Rcall=q+\kappa S-qaM$ prices only model calls: it keeps the call price $a$ but makes extra dispatches free ($b=0$), testing whether rewarding merges alone invites padding.
Conversely, $\Rdispatch$ keeps the dispatch price $b$ but lowers the call price from $a$ to $\gamma$: it removes the explicit per-call charge ($\alpha=0$) but retains the merge bonus $\gamma$, which acts as a small call price.
This variant tests how much of the savings depends on a large call price.
Together with the task reward of \cuagym, $\Rtask=q$, and the full reward $\Rfull$, they form the reward ablation (\cref{tab:reward-ablation}).
To trace the trade-off between success and cost, we further run cost-aware RL from \btracesft with both prices scaled by 0.5, 2, and 4, that is, at $(a/2,b/2)$, $(2a,2b)$, and $(4a,4b)$, with $\kappa$ recomputed from the scaled prices in each run.

\paragraph{Metrics.}
Quality is measured by the strict success rate ($\SR$), the share of valid runs with $S=1$ averaged over tasks, and by the quality rate ($\QR$), the mean evaluator score, which also credits partially completed tasks.
For efficiency we report model calls $M$, tool dispatches $L$, the \emph{chunk ratio} (the share of calls that execute at least two complete operations), and operations per call.
We also report input and output tokens and estimated inference \emph{cost}, computed using the same \qwenmodel token prices for all systems (\cref{tab:hyperparams}).

\section{Results}
\label{sec:results}

We organize the results around three questions: how \lookagain affects task success and efficiency (RQ1), and what \btrace supervision (RQ2) and the cost-aware reward (RQ3) each contribute.

\subsection{RQ1: How does \texorpdfstring{\lookagain}{\lookagainname} affect task success and efficiency?}
\label{sec:results-savings}
\lookagain is more successful than \baseagent and observes far less often (\cref{tab:main}).
Strict success rises from 48.20\% to 55.03\%, a gain of 6.83 points, while model calls fall by 31.3\% and inference cost by 45.9\%.
The savings come from fewer observations rather than shorter trajectories: \lookagain executes about as many dispatches per task as \baseagent (25.00 vs.\ 25.90) but groups them, so that 39.74\% of its calls execute at least two operations, against 4.19\% for \baseagent.
Input tokens fall even more than calls, by 46.6\%, because each removed call eliminates its own request and also shortens the history that every later request resends (\cref{fig:motivation}(b)).

The advantage persists against the four stronger systems trained with RL but without \btrace supervision, although the margin in success narrows.
\lookagain exceeds them by 3.2 to 6.1 points of strict success at 26\% to 39\% lower cost, and in both panels of \cref{fig:frontier} it lies above and to the left of \baseagent, \taskrl, and \costrl.

The efficiency gains hold across applications and transfer to a second benchmark.
\lookagain costs less than \baseagent in all ten \osworld domains and is also more successful in eight (\cref{app:domains}).
On WebArena-Verified, without further training, it makes 35.7\% fewer calls at 51.3\% lower cost and raises strict success from 25.94\% to 28.31\% (\cref{app:webarena}).

\subsection{RQ2: What does \texorpdfstring{\btrace}{\btracename} supervision contribute?}
\label{sec:refine}
On \osworld, only systems trained on \btrace targets learn to group operations, doing so in 26\% to 67\% of their calls.
Every other system executes at least two operations in fewer than 5\% of its calls, whether \baseagent is prompted with \cref{def:support}, offered fixed multi-operation routines (\cref{app:baselines}), trained with RL under either reward, or fine-tuned on the original demonstrations with or without RL (\cref{tab:main}).
RL even lowers the chunk ratios of \baseagent and \originsft, to between 2.02\% and 2.78\%, so within our budget of 50 updates it does not discover grouping on its own.
Without \btrace supervision, calls therefore fall only when dispatches do: \originsft with cost-aware RL makes 20.6\% fewer calls than \baseagent by executing 21.2\% fewer dispatches.

\begin{table}[t]
\centering\small
\setlength{\tabcolsep}{3pt}
\tabsetup[1.15]
\begin{tabularx}{\columnwidth}{X*{5}{c}}
\toprule
\headrow \THead{SFT targets} & \THead{$\SR$}\,$\uparrow$ & \THead{$\QR$}\,$\uparrow$ & \THead{Calls}\,$\downarrow$ & \THead{Chunk}\,$\uparrow$ & \THead{$\boldsymbol{L}$}\,$\downarrow$ \\
\midrule
\oursrow \TKey{Self-refined} & 47.00 & 48.55 & 14.75 & 66.67 & 27.86 \\
Unrefined & 36.75 & 37.50 & 20.93 & 29.53 & 27.63 \\
\bottomrule
\end{tabularx}
\caption{Self-refinement ablation on \osworld (SFT only, same base model and \btrace chunk plans). Targets come from the \planrenderer (Unrefined) or the target model's aligned rewrites (Self-refined). $\SR$, $\QR$, and chunk ratio are percentages.}
\label{tab:ablations}
\end{table}

\begin{table*}[t]
\centering\small
\setlength{\tabcolsep}{3.8pt}%
\tabsetup[1.15]
\begin{tabularx}{\textwidth}{Xc*{9}{c}}
\toprule
 & & \multicolumn{2}{c}{\THead{Accuracy}} & \multicolumn{4}{c}{\THead{Calls and execution}} & \multicolumn{2}{c}{\THead{Tokens (K)}} & \THead{Cost} \\
\cmidrule(lr){3-4}\cmidrule(lr){5-8}\cmidrule(lr){9-10}\cmidrule(l){11-11}\addlinespace[1.5pt]
\headrow \THead{Reward} & \THead{$\boldsymbol{(a,b)}$} & \THead{$\SR$\,(\%)}\,$\uparrow$ & \THead{$\QR$\,(\%)}\,$\uparrow$ & \THead{Calls}\,$\downarrow$ & \THead{$\boldsymbol{L}$}\,$\downarrow$ & \THead{Chunk\,(\%)}\,$\uparrow$ & \THead{Ops/call}\,$\uparrow$ & \THead{In}\,$\downarrow$ & \THead{Out}\,$\downarrow$ & \THead{USD}\,$\downarrow$ \\
\midrule
$\Rtask$ & $(0,0)$ & 55.12 & 57.00 & 18.66 & 24.76 & 26.36 & 1.37 & 504.88 & 6.21 & 0.1082 \\
$\Rcall$ & $(a,0)$ & 54.57 & 56.32 & 16.62 & 24.99 & 36.03 & 1.54 & 425.75 & 6.09 & 0.0925 \\
$\Rdispatch$ & $(\gamma,b)$ & 55.22 & 57.21 & 18.29 & 24.93 & 27.79 & 1.51 & 489.01 & 6.48 & 0.1055 \\
\oursrow \TKey{$\boldsymbol{\Rfull}^{\star}$} & $(a,b)$ & 55.03 & 57.37 & 16.49 & 25.00 & 39.74 & 1.63 & 405.12 & 5.54 & 0.0877 \\
\midrule
$\Rfull$ & $(a/2,b/2)$ & 55.31 & 57.40 & 17.39 & 24.96 & 31.21 & 1.48 & 417.71 & 5.85 & 0.0906 \\
$\Rfull$ & $(2a,2b)$ & 51.34 & 53.23 & 15.93 & 23.96 & 32.68 & 1.55 & 392.18 & 5.91 & 0.0857 \\
$\Rfull$ & $(4a,4b)$ & 49.31 & 51.00 & 15.07 & 24.97 & 42.56 & 1.68 & 356.55 & 5.57 & 0.0782 \\
\bottomrule
\end{tabularx}
\caption{Reward ablation (top) and price sweep (bottom) for RL from \btracesft on \osworld. $(a,b)$ are the call and dispatch prices of \cref{eq:effective-prices}, and $\gamma=a/33$ is the merge bonus. The sweep scales both prices of $\Rfull$ with corresponding $\kappa$ for each setting. $\star$ marks \lookagaincua.}
\label{tab:reward-ablation}
\end{table*}

\btrace supervision helps both before and after RL.
Before RL, \btracesft already makes 38.6\% fewer calls than \baseagent at less than half its cost while nearly matching its strict success (47.00\% vs.\ 48.20\%), whereas SFT on the original single-operation demonstrations lowers strict success to 43.95\% without enabling grouping.
After RL, \btracesft is the most successful initialization under both rewards; under the task reward, for example, it reaches 55.12\% against 51.16\% from \baseagent.

The success of \btracesft relies on self-refinement (\cref{tab:ablations}).
With the \btrace chunk plans held fixed, training on the target model's own rewrites instead of the \planrenderer's text raises strict success from 36.75\% to 47.00\%, more than doubles the chunk ratio, and cuts calls by 29.5\% with nearly the same number of dispatches.

\subsection{RQ3: What does the cost-aware reward contribute?}
\label{sec:drivers}
The cost-aware reward determines how much of the grouping learned from \btrace supervision survives RL.
From \btracesft, both rewards raise strict success by about 8 points, to 55.12\% under the task reward and 55.03\% under the cost-aware reward.
The task reward, however, lowers the chunk ratio from 66.67\% to 26.36\%, whereas the cost-aware reward lowers it only to 39.74\%.
At similar success, the cost-aware reward therefore makes 11.6\% fewer calls (16.49 vs.\ 18.66) at 18.9\% lower cost.

These savings stem mainly from the call price (\cref{tab:reward-ablation}).
The two rewards with the full call price $a$, $\Rcall$ and $\Rfull$, make about 16.5 calls per task with chunk ratios of 36\% to 40\%, whereas $\Rtask$, which has no call price, and $\Rdispatch$, whose call price is only $\gamma=a/33$, make about 18.5 calls with chunk ratios of 26\% to 28\%.
Strict success (54.57\% to 55.22\%) and dispatches (24.76 to 25.00) barely differ across the four rewards.
In particular, removing the dispatch price causes no padding at these prices and this training budget: $\Rcall$ executes no more dispatches than $\Rfull$ (24.99 vs.\ 25.00).

Scaling both prices traces a trade-off between success and efficiency (\cref{fig:frontier}).
From half to four times the default prices, calls per task fall from 17.39 to 15.07 and cost from \$0.0906 to \$0.0782.
Strict success stays near 55\% up to the default prices but drops to 51.34\% and 49.31\% at two and four times, making the default the largest tested scale without a loss of success.
Even at four times, strict success remains 1.11 points above \baseagent with 37.2\% fewer calls.

\section{Conclusion}
\label{sec:conclusion}

To act efficiently, a computer-use agent should decide not only what to do next but also when it needs another observation.
We formulate this decision as learning observation boundaries and ground it in pre-execution support.
For supervision, \btrace infers boundaries from single-operation demonstrations, justifying every removed boundary with step-traced evidence available before execution and recording why every chunk ends.
Self-refined SFT then teaches the target model to place these boundaries itself, and cost-aware RL further refines them in interactive rollouts with a reward that credits merging and charges for every dispatch.
On \osworld, \lookagain raises strict success over the base model from 48.20\% to 55.03\% with 31.3\% fewer model calls and 45.9\% lower inference cost, and it matches the success of task-reward RL from the same initialization with 11.6\% fewer calls.

\section*{Limitations}

\paragraph{Scope.}
We study screenshot-based agents on desktop tasks, with one transfer evaluation on browser tasks.
Whether the learned observation boundaries transfer to mobile agents, or to agents that observe structured state such as accessibility trees, therefore remains untested.

\paragraph{Model scale.}
All trained systems in this paper are based on \qwenmodel.
Because of compute cost, we have not run end-to-end supervised fine-tuning or interactive reinforcement learning on much larger agents.

\section*{Ethical Considerations}

\paragraph{Data.}
Our work builds on \agentnet demonstrations, \cuagym tasks, and the \osworld benchmark.
Their screenshots, task descriptions, and typed text can contain personal information, and our training targets keep every typed literal of the demonstrations verbatim.

\paragraph{Open-loop execution and misuse.}
An agent that executes several operations without looking can cause unintended effects before it observes them, and some effects cannot be undone.
To limit this risk, our experiments execute actions only inside virtual machines provisioned for the benchmark tasks.
In deployment, an agent should keep consequential operations behind an observation and, where appropriate, behind human authorization.

\bibliography{custom}

\clearpage
\appendix
\section{\texorpdfstring{\btrace}{\btracename} Construction and Information Access}
\label{app:btrace}

This appendix describes how \btrace (\cref{sec:btrace}) turns single-operation demonstrations into supervision for observation boundaries.
It covers candidate formation (\cref{app:btrace-candidates}), admissible evidence (\cref{app:evidence}), verification and selection (\cref{app:selection}), rendering and self-refinement (\cref{app:self-refinement}), and the information available to each prompted model (\cref{app:prompts}).

\subsection{From demonstrations to candidate chunks}
\label{app:btrace-candidates}
We build \btrace supervision from \agentnet demonstrations that are annotated as completed \citep{wang2025opencua}.
Each demonstration is parsed into a sequence of typed GUI primitives that remains fixed throughout construction. Actions are never changed or reordered, and every selected chunk consists of consecutive actions from the original trajectory. The language-model roles provide natural-language judgments, while the operations in every target come from the fixed sequence.
The target model later writes its own reasoning and tool calls for these operations (\cref{app:self-refinement}).

A step is eligible for merging when its action can be parsed, its screenshot is available, and its annotation does not mark it as incorrect or redundant. Ineligible steps stay unchanged in the trajectory history.
A terminate action may close a chunk but cannot be followed by another action in it.
From the resulting sequence we form candidate spans of consecutive steps, each with a well-defined first screenshot, its START.
For each span, \btrace asks the question of \cref{def:support}: given the task, the history completed before START, and the START screenshot, can every action in the span be justified without the intermediate screenshots that the demonstrator saw?
If not, the chunk ends before the first action whose evidence falls short.

\subsection{Evidence records and admissible information}
\label{app:evidence}
For a candidate chunk that begins at source step $s$, every proposed continuation must be grounded in information available at START: the task, the START screenshot, interactions already in the history, and effects of earlier actions in the chunk that the same information determines.
An object or outcome that first appears in an intermediate screenshot, which the chunked agent never receives, is not admissible.

\begin{table*}[!tp]
\centering\small
\tabsetup[1.15]
\setlength{\tabcolsep}{4pt}
\begin{tabularx}{\textwidth}{>{\raggedright\arraybackslash}p{0.20\textwidth}>{\raggedright\arraybackslash}p{0.20\textwidth}Y}
\toprule
\headrow \THead{Source} & \THead{Cited step} & \THead{Permitted use} \\
\midrule
\tgroup{3}{Admissible evidence}
Task instruction & None & The user's goal, specified text, and task-provided constants. \\
\addlinespace[2pt]
START screenshot & Step $s$, before its action & Controls, text, and visual state visible immediately before step $s$. \\
\addlinespace[2pt]
Completed history & A step $t<s$ & Observations and actions strictly preceding step $s$. \\
\addlinespace[2pt]
Deterministic effect & Step $t\in[s,e]$ and its action & Justified effects of an earlier action, used only by later actions in the same span. \\
\midrule
\tgroup{3}{Interpretation only}
Demonstrator intent & Step $t\in[s,e]$ whose operation it interprets & Identifies which action a recorded operation attempts. \\
\bottomrule
\end{tabularx}
\caption{Evidence sources for a candidate chunk $[s,e]$ spanning source steps $s$ to $e$. Only admissible sources can justify a continuation; demonstrator intent only interprets recorded operations.}
\label{tab:evidence-kinds}
\end{table*}

The evidence must establish two kinds of preconditions.
\emph{Operational preconditions} establish that an action can be applied to its intended target. \emph{Decision preconditions} establish that the action, with its exact target and material arguments, remains the right choice across plausible task-relevant outcomes of preceding actions and that the continuation discards no information the task still needs (\cref{def:support}).
An executable action whose appropriateness depends on an unseen dialog, for example, does not qualify.

\btrace records this reasoning action by action, in four kinds of records.
An \emph{evidence claim} states one checkable fact and its source, identified by step as in \cref{tab:evidence-kinds}: a claim about START carries the index $s$, a claim about the history carries the index of the earlier step that established the fact, and a claim about a deterministic effect carries the step and the exact action that produce it.
An \emph{action binding} connects a fixed action to the claims that support it.
A \emph{transition proof} explains why no new observation is needed between two consecutive actions: what the earlier action changes, why that change is determined, and why none of its plausible outcomes would alter the next action.
A \emph{stop record} identifies where the chunk ends and what must be observed before acting again.

The step indices make every justification traceable.
For each action in an accepted chunk, the binding lists the claims supporting it, and each claim points to the step that supplied the fact. Each removed boundary can therefore be traced back to its supporting screenshots and actions.
The indices also allow admissibility to be checked against the order of events: a claim may support an action only if every step it cites is available before that action. The cited source must be START, a step before $s$, or an earlier action in the span. A claim with multiple sources becomes available only when all of them are available.

In the search example of \cref{fig:concept}, clicking the visible field, typing the query given in the task, and pressing Enter are all decided at START, whereas the result to select has not yet been observed. \btrace therefore lets the first three operations share a decision and ends the chunk before result selection, so the boundary is set by the information dependence.

The evidence-construction roles may inspect the full demonstration.
A later screenshot can reveal a menu, dialog, or result on which the next decision depends, providing a reason to retain the boundary.
Positive justifications must cite evidence admissible at START: programmatic checks on source scope and temporal order reject claims that cite later observations or premature action effects, and the \evidenceadjudicator judges whether the cited evidence supports each claim (\cref{app:selection}).

\subsection{Candidate proposal, verification, and selection}
\label{app:selection}
A justification for a short span does not carry over to a longer one.
For instance, steps $[i,i{+}1]$ may be justified from the screenshot before step~$i$, while $[i{+}1,i{+}2]$ relies on a fact first observed after step~$i$. Combining the two approvals would wrongly allow the merged chunk $[i,i{+}2]$ to use that intervening observation.
We therefore evaluate every longer candidate from its \emph{own} START instead of composing pairwise decisions.

\btrace combines conservative local checks with a search for useful longer spans.
The \boundaryverifier (\pverifier) first examines every pair of adjacent eligible steps, and the \spanproposer (\pproposer) then proposes longer candidates, treating the local decisions as suggestions.
The \evidenceadjudicator (\padjudicator) accepts a candidate only when its action-level and transition-level claims are supported.
A deterministic validation stage uses the cited step indices to check that citations satisfy the source and temporal restrictions, that each coordinate action is grounded in a claim about START, and that the records match the fixed action sequence.
The coordinate requirement is stricter than \cref{def:support}, which would also admit a pointer target whose position follows from an earlier action in the chunk. We impose it because such a position cannot be checked against an admissible screenshot. This restriction can only shorten chunks, not admit an unsupported one.
Among the accepted candidates, weighted interval scheduling selects non-overlapping spans, giving priority to coverage of source steps and breaking ties by agreement between the two proposal stages and then by fewer chunks.
A selected span whose evidence record turns out to be incomplete is discarded without reselection.
Its steps are retained as context but excluded from the SFT loss.

Every chunk ends with an explicit reason.
An \emph{observation stop} names the information that only a fresh screenshot can provide. A supported terminate action closes a chunk once the task is shown to be complete, and a chunk can also end with the demonstration itself.
A failed evidence check instead ends the chunk at a conservative \emph{quality stop}, which records only that \btrace could not justify a longer chunk.

Each selected multi-operation chunk is therefore a positive example of justified continuation and of a permissible place to stop.
A quality stop is kept as a response ending but never labeled as a necessary observation.
Source steps left single, unselected spans, and failed renderings are retained as context but excluded from the SFT loss, so incidental splits never become negative supervision.

\subsection{Rendering and self-refinement}
\label{app:self-refinement}
An accepted \btrace span specifies \emph{what} the model should do and \emph{where} and \emph{why} the response ends, but not how the target model would best put it into words.
The \planrenderer (\prenderer) first uses the admissible evidence and stopping rationale to write a short reasoning trace and a description of the fixed operations. The exact tool calls come from the fixed action sequence.
A semantic guard rejects renderings with unsupported statements, including references to future outcomes. Earlier context steps are normalized under the same evidence restriction, so the training prefix describes only information available at START.
The rendered text states its evidence in natural language.
Step indices and claim identifiers stay in the construction records.

Self-refinement changes how a \btrace target is expressed and keeps its boundary plan and evidence records.
The target model, \qwenmodel, receives the ordinary interaction prefix up to START and a planning note describing the intended chunk (\btrace's output).
It then generates its own reasoning and tool calls for the full chunk, without access to later screenshots or the demonstrated tool calls.
A response is kept only if it matches the demonstrated operations one to one in type, order, and material arguments, such as typed text and keyboard inputs. A text filter also removes responses whose reasoning refers to the planning note or narrates the response protocol.
Reasoning and tool calls come from a single response and are trained together.

Each training row consists of the prefix ending at a selected chunk's START and the corresponding self-refined target. Only the target contributes to the SFT loss.
We train a fresh LoRA adapter \citep{hu2022lora} from the base model in a single stage, on multi-operation targets only.
Each target ends where its stop record keeps a boundary, so it teaches where a justified chunk may end as well as which boundaries to remove.
\Cref{tab:ledger} traces the size of the resulting training set.

\begin{table}[!tp]
\centering\small
\tabsetup[1.12]
\setlength{\tabcolsep}{5pt}
\begin{tabularx}{\columnwidth}{Yr}
\toprule
\headrow \THead{Stage or property} & \THead{Count} \\
\midrule
Demonstrations with a trainable segment & 15{,}964 \\
Candidate multi-operation targets & 36{,}675 \\
\quad Ordinary & 32{,}278 \\
\quad Terminal & 4{,}397 \\
Retained after operation alignment & 34{,}832 \\
\textbf{Retained after text filtering} & \textbf{34{,}291} \\
\midrule
\tgroup{2}{Retained targets by type}
\quad Ordinary & 30{,}122 \\
\quad Terminal & 4{,}169 \\
\midrule
\tgroup{2}{Retained targets by platform}
\quad Windows & 18{,}689 \\
\quad macOS & 8{,}356 \\
\quad Ubuntu & 7{,}246 \\
\midrule
Mean tool calls per target & 2.71 \\
\bottomrule
\end{tabularx}
\caption{\btrace targets through candidate generation, operation alignment, and text filtering, with retained targets broken down by type and platform.}
\label{tab:ledger}
\end{table}

\subsection{Prompt roles and information access}
\label{app:prompts}
The evidence-construction roles read the whole recorded trajectory to locate dependencies, but accept a continuation only when supported by evidence available to the policy at START.
\Cref{tab:prompt-contracts} lists, for every prompted model, what it receives and what it may not use as positive support.

\begin{table}[!tp]
\centering\small
\tabsetup[1.15]
\setlength{\tabcolsep}{4pt}
\begin{tabularx}{\columnwidth}{>{\raggedright\arraybackslash}p{0.20\columnwidth}Y}
\toprule
\headrow \THead{Property} & \THead{Details} \\
\midrule
\tgroup{2}{\pverifier--\padjudicator: evidence construction}
\quad Input & Full demonstration: fixed operations, screenshots, and source reasoning. \\
\quad Output & Evidence-supported boundary/span judgments. \\
\quad Rule & Later screens may identify a stop, never justify a continuation. \\
\midrule
\tgroup{2}{\prenderer: \planrenderer and guard}
\quad Input & Approved chunk plan, START, and admissible evidence. \\
\quad Output & Reasoning text, written and checked. \\
\quad Rule & Later screenshots and demonstrated tool calls are withheld. \\
\midrule
\tgroup{2}{Context normalizer and semantic guard}
\quad Input & Recorded prefix, START-grounded evidence, and source prose. \\
\quad Output & Earlier context without future claims. \\
\quad Rule & Later screenshots are withheld. \\
\midrule
\tgroup{2}{Self-refinement (\qwenmodel)}
\quad Input & Prefix through START and the \btrace planning note. \\
\quad Output & Own reasoning and tool calls. \\
\quad Rule & Demonstrated tool calls and later screenshots are withheld. \\
\midrule
\tgroup{2}{Policy (SFT rows)}
\quad Input & Ordinary policy context through START. \\
\quad Output & Prediction of the self-refined target. \\
\quad Rule & No construction-only planning notes or model guidance. \\
\bottomrule
\end{tabularx}
\caption{Information access across \btrace construction and self-refined SFT. \pverifier--\padjudicator are the \boundaryverifier, \spanproposer, and \evidenceadjudicator. \pverifier judgments guide \pproposer, and \padjudicator receives both outputs.}
\label{tab:prompt-contracts}
\end{table}

\paragraph{The continuation rule of the construction prompts.}
The shared construction instruction asks the model to separate whether an action \emph{can be executed} from whether taking it is \emph{already justified}, and to end the response before the first action whose exact form would change across the plausible task-relevant outcomes of the preceding operations.
It also limits the use of earlier action effects. Clicking a visible input field establishes keyboard focus, so a task-specified string can be typed without looking again. It does not, however, justify selecting an object that appears only in a future search result. Nor is the expected effect of pressing Enter evidence that the result appeared or that the task was completed.
The agent may continue without observing an intermediate result only if its next operation is invariant to that result, already grounded at START, and neither reads, consumes, nor erases it.
Positive claims must be stated separately and linked to an admissible evidence source, and missing evidence is never filled in with assumed facts.

\section{Experimental Details}
\label{app:protocol}

This appendix specifies the interaction units (\cref{app:units}), the motivation study (\cref{app:motivation}), the training protocol (\cref{app:rl}), and all settings (\cref{app:hyper}).
Throughout, we distinguish model calls from complete GUI operations and dispatches, and we hold the interaction protocol fixed whenever we compare initializations or rewards.

\subsection{Interaction units and efficiency measures}
\label{app:units}
A \emph{source step} is a demonstration record that contains an observation and an action.
A \emph{model call} is one policy generation, which may produce several tool calls.
A \emph{complete operation} is one logical GUI action.
It can consist of several typed primitives, as when a drag is implemented as a mouse move followed by a left click drag tool call.
A \emph{tool dispatch}, or \emph{dispatch}, is a tool call that is actually sent to the environment. A tool call that is generated but not dispatched consumes tokens without adding a dispatch.
Explicit waits and terminate actions are dispatched, whereas internal executor expansions, task setup, and screenshots captured solely by the infrastructure are not.

For an episode with $M$ model calls, let $k_j$ be the number of dispatches after call $j$ and $K_j$ the number of complete operations executed by that call, which is zero when the call executes none.
We use
\[
\begin{aligned}
L&=\sum_{j=1}^{M}k_j,\qquad E=\sum_{j=1}^{M}\mathbf{1}[k_j=0],\\
B&=\sum_{j=1}^{M}\max(k_j-1,0).
\end{aligned}
\]
Here $L$ is the total number of dispatches, $B$ the merge surplus (the dispatches beyond the first in each nonempty call), and $E$ the number of calls that dispatch nothing.
The chunk ratio is the fraction of calls with $K_j\ge2$, and operations per call is the average number of complete operations per call.
The reward uses $B$, which counts surplus dispatches (\cref{eq:reward}).
The chunk ratio is computed from the complete-operation counts $K_j$.
\Cref{tab:counters} summarizes the counters.

\begin{table}[!tp]
\centering\small
\tabsetup[1.15]
\setlength{\tabcolsep}{5pt}
\begin{tabularx}{\columnwidth}{>{\centering\arraybackslash}p{3.3em}Y}
\toprule
\headrow \THead{Symbol} & \THead{Meaning} \\
\midrule
$M$ & All model calls, including terminal, invalid, and truncated ones. \\
$k_j$ & Dispatches after call $j$, from which $L$, $B$, and $E$ are counted. \\
$K_j$ & Complete GUI operations executed by call $j$, which define the chunk ratio and operations per call. \\
$L$ & Total dispatches, $\sum_j k_j$. \\
$B$ & Merge surplus, $\sum_j\max(k_j-1,0)$. \\
$E$ & Calls that dispatch nothing, $\sum_j\mathbf{1}[k_j=0]$. \\
\bottomrule
\end{tabularx}
\caption{Episode counters. $k_j$ counts tool calls dispatched after call $j$, whereas $K_j$ counts complete GUI operations, each of which may span several tool calls.}
\label{tab:counters}
\end{table}

\subsection{Motivation study}
\label{app:motivation}
\paragraph{Multi-operation calls.}
The motivation study (\cref{fig:motivation}(a)) compares \qwenmodel \citep{qwen35}, \opencuamodel \citep{wang2025opencua}, and \evocuamodel \citep{xue2026evocua} under their released prompts and under a guided prompt that explicitly encourages more than one tool call per response.
Because the released \osworld Qwen prompt asks for one tool call per response, the guided condition separates limits imposed by the instruction format from the model's own tendency to group operations.
For all three agents (\cref{tab:baselines}), the guided condition adds the same instruction (\cref{prompt:guided}), which encourages multiple tool calls and overrides any original one-tool-call restriction. The instruction gives no examples of evaluated tasks, imposes no minimum chunk length, and leaves the tool schema, parser, and execution semantics unchanged.
We report strict task success and the fraction of multi-operation calls.

\begin{table}[!tp]
\centering\small
\tabsetup[1.15]
\setlength{\tabcolsep}{3pt}
\begin{tabularx}{\columnwidth}{l>{\footnotesize\raggedright\arraybackslash}X}
\toprule
\headrow \THead{Agent} & \THead{Checkpoint} \\
\midrule
\qwenmodel & Qwen/\allowbreak Qwen3.5-27B \\
\opencuamodel & xlangai/\allowbreak OpenCUA-32B \\
\evocuamodel & meituan/\allowbreak EvoCUA-32B-20260105 \\
\bottomrule
\end{tabularx}
\caption{Agents of the motivation study. Each runs with its released \osworld prompt, and the guided condition adds the same multi-tool-call instruction to all three.}
\label{tab:baselines}
\end{table}
All six conditions run the same 50 \osworld tasks once, under the evaluation limits of \cref{tab:hyperparams}.
Operations per call and the chunk ratio count complete executed operations per logical model call.

\paragraph{Input-token profiling.}
\Cref{fig:motivation}(b) characterizes the input cost of the base \qwenmodel agent before any boundary learning, over the 50 original-prompt episodes of \cref{fig:motivation}(a).
For every request, we count text and image input tokens using the \qwenmodel tokenizer, chat template, and image geometry, then sum them over the episode.
The 1,194 requests carry 36,376,210 input tokens, or 30,466 per request on average.
Because every request resends the retained history, cumulative input grows faster than linearly with the number of model calls $M$: an ordinary least-squares fit over episodes of 5 to 45 calls gives $\widehat T(M)=-140{,}935+25{,}959M+322.2M^2$ ($R^2=0.999$).

\paragraph{Potential savings in base trajectories.}
To estimate how many calls could be avoided without changing the executed actions, we apply the evidence rules of the \boundaryverifier, \spanproposer, and \evidenceadjudicator, together with the structural checks of \btrace, directly to the same 50 recorded trajectories.
Each model call becomes a source step, and a boundary counts as removable when the call after it lies inside an accepted chunk rather than at its beginning.
Of the 1,105 eligible boundaries between consecutive non-terminal calls (the 39 boundaries before a terminal call are excluded), 391 (35.4\%) can be removed. The other 714 are kept: 543 end at an observation stop, and 171 at a quality stop, where the evidence could not justify removing them (\cref{app:selection}). The trajectories therefore need 803 calls instead of 1,194 (32.7\% fewer).
By the operation after the boundary, 153 of 205 keyboard-shortcut, 97 of 169 text-entry, 101 of 607 click, and 40 of 124 other boundaries can be removed (\cref{fig:motivation}(c)).

We count the input tokens of both schedules without executing any GUI action.
A merged response retains the START image and the reasoning before its first tool call, then concatenates the original actions in order. Single-step responses are unchanged. We reapply the native history policy of \qwenmodel (100 turns and 20 images, with 10 images folded out at a time) to the retained calls.
Input tokens fall from 36,376,210 to 21,020,848 (42.2\% fewer), because each removed call saves its own request and also shortens the history of every later request (\cref{fig:motivation}(b)).
When each request's change is assigned to the category of the boundary before it, input tokens fall by 81.5\% for keyboard shortcuts, 65.8\% for text entry, 24.7\% for clicks, and 32.9\% for other operations.
First requests are unchanged, and terminal requests save 22.9\% through their shorter history.
These are \emph{potential savings under the \btrace criterion}. \Cref{sec:results-savings} measures the savings that \lookagain realizes.

\subsection{Supervised and reinforcement learning}
\label{app:rl}
\paragraph{SFT.}
All fine-tuning experiments use \qwenmodel.
\originsft learns from original single-operation \agentnet demonstrations, and \btracesft from the 34{,}291 self-refined chunks of \cref{app:btrace}.
The self-refinement ablation uses the same 34{,}291 \btrace chunk plans, but pairs the Thought and Action rendered by the \planrenderer with the demonstrated tool calls, rather than using the target model's rewrites.
Each SFT run starts from the base model with a fresh LoRA adapter and trains on the designated response targets only. \Cref{tab:hyperparams} lists the SFT settings.

\paragraph{RL.}
RL uses GRPO \citep{shao2024deepseekmath} in \cuagym \citep{wang2026cuagym}, implemented with verl \citep{sheng2025hybridflow}, and starts from the corresponding base or SFT initialization.
Every run uses the same task distribution, per-episode call and dispatch limits, sampling protocol, and optimization budget.
For a run initialized from an SFT model, the SFT adapter is merged into the starting backbone and a fresh RL adapter is trained, with the starting policy as the KL reference.
A group contains several rollouts of the same task. Episodes with evaluator errors are excluded rather than assigned a zero score. For the $n$ valid episodes $\mathcal{G}_{\mathrm{valid}}$ in a group, the group-centered advantage without normalization is
\begin{equation}
\widehat{\mathcal A}_i=R_i-\frac{1}{n}\sum_{u\in\mathcal{G}_{\mathrm{valid}}}R_u.
\label{eq:group-advantage}
\end{equation}
RL uses no boundary-level reward or local merge label in order to keep the reward verifiable.
The main evaluation crosses three initializations (\baseagent, \originsft, and \btracesft) with no RL, task-reward RL, and cost-aware RL (\cref{tab:main}).
From \btracesft, $\Rcall$ and $\Rdispatch$ separate the call price from the dispatch price, and three further runs scale both prices of $\Rfull$ by 0.5, 2, and 4, with $\kappa$ recomputed from the scaled prices.

\paragraph{Tasks and checkpoint selection.}
We filter \cuagym tasks to obtain a verified set of 8{,}575 desktop training tasks and 32 held-out development tasks. Verification requires executable environment initialization and task evaluators.
RL samples the training tasks, and the 32 development tasks are used to select checkpoints and prices.
The task manifest and the number of repetitions are fixed in advance. None of these choices uses \osworld test outcomes.

\subsection{Hyperparameters and implementation settings}
\label{app:hyper}
\Cref{tab:hyperparams} lists the parameters that determine the training objective and the interaction budget.
The full reward uses the call price $a=0.0033$ and the dispatch price $b=0.00005$, so every dispatch carries the coefficient $a+b=0.00335$ in \cref{eq:reward}.
Our implementation computes the same reward with the prices of \cref{eq:implementation-prices}, $(\alpha,\beta,\gamma)=(0.0032,\,0.00015,\,0.0001)$, so that $a=\alpha+\gamma$ and $b=\beta-\gamma$ (\cref{app:prices}).
Each reward variant and price-sweep setting in \cref{tab:reward-ablation} uses its own $(a,b)$ and the training caps $\Mmax=45$ and $\Lmax=300$ to set $\kappa=a\Mmax+b\Lmax$.
The success bonus therefore changes with the prices and is not tuned independently.

We estimate inference cost using the token prices in \cref{tab:hyperparams}: a call with $\Tin$ input and $\Tout$ output tokens costs $(0.195\,\Tin+1.56\,\Tout)\times10^{-6}$ dollars.
Input tokens include image tokens and resent history, and output tokens include reasoning. An episode's cost is the sum over all its calls.
The same prices apply to every system, since all share the \qwenmodel backbone.

\begin{table}[!tp]
\centering\small
\tabsetup[1.12]
\setlength{\tabcolsep}{3pt}
\begin{tabularx}{\columnwidth}{Yr}
\toprule
\headrow \THead{Parameter} & \THead{Value} \\
\midrule
\tgroup{2}{Main evaluation and inference cost}
\quad Evaluation tasks & 361 \\
\quad Evaluation runs & 3 \\
\quad Inference temperature & 0.6 \\
\quad Inference top-$p$ & 0.95 \\
\quad Model calls $\Mmax$ & 45 \\
\quad Dispatches $\Lmax$ & 300 \\
\quad Output tokens $\Tmax$ & 2{,}048 \\
\quad Input token price & \$0.195 \\
\quad Output token price & \$1.56 \\
\midrule
\tgroup{2}{Reward}
\quad Success threshold $\taus$ & $1-10^{-6}$ \\
\quad Call charge $\alpha$ & 0.0032 \\
\quad Dispatch charge $\beta$ & 0.00015 \\
\quad Merge bonus $\gamma$ & 0.0001 \\
\addlinespace[2pt]
\quad $\Rtask\;(a,b,\kappa)$ & $(0,\,0,\,0)$ \\
\quad $\Rcall\;(a,b,\kappa)$ & $(0.0033,\,0,\,0.1485)$ \\
\quad $\Rdispatch\;(a,b,\kappa)$ & $(0.0001,\,0.00005,\,0.0195)$ \\
\oursrow \quad \TKey{Full $\boldsymbol{\Rfull}\;(a,b,\kappa)$} & \TKey{$\boldsymbol{(0.0033,\,0.00005,\,0.1635)}$} \\
\quad Sweep $0.5\times$ $(a,b,\kappa)$ & $(0.00165,\,0.000025,\,0.08175)$ \\
\quad Sweep $2\times$ $(a,b,\kappa)$ & $(0.0066,\,0.0001,\,0.327)$ \\
\quad Sweep $4\times$ $(a,b,\kappa)$ & $(0.0132,\,0.0002,\,0.654)$ \\
\midrule
\tgroup{2}{SFT and RL settings}
\quad SFT LoRA rank & 64 \\
\quad SFT LoRA scaling & 128 \\
\quad SFT Learning rate & $10^{-5}$ \\
\quad RL LoRA rank & 64 \\
\quad RL LoRA scaling & 128 \\
\quad RL Learning rate & $10^{-5}$ \\
\midrule
\tgroup{2}{RL optimization (GRPO)}
\quad Verified training tasks & 8{,}575 \\
\quad Development tasks & 32 \\
\quad Update steps per run & 50 \\
\quad Tasks per step & 8 \\
\quad Rollouts per task & 16 \\
\quad PPO epochs per update & 1 \\
\quad Optimizer & AdamW \\
\quad Warm-up steps & 5 \\
\quad Gradient clipping & 1 \\
\quad Adapter scope & Language backbone \\
\quad Clipping ratio & 0.2 \\
\quad KL loss coefficient & 0.001 \\
\quad Sampling temperature & 1.0 \\
\quad Sampling top-$p$ & 0.9 \\
\quad Development decoding & Greedy \\
\midrule
\tgroup{2}{Supervised fine-tuning}
\quad Warm-up updates & 50 \\
\quad Learning-rate schedule & Cosine decay \\
\quad Epochs & 1 \\
\quad Effective batch size & 16 \\
\quad GPUs & 4 \\
\quad Examples per GPU & 1 \\
\quad Gradient accumulation & 4 steps \\
\quad Max. sequence length & 131{,}072 \\
\bottomrule
\end{tabularx}
\caption{Training and evaluation settings. Token prices are in USD per million tokens for \qwenmodel from OpenRouter, and each reward lists its call price $a$, dispatch price $b$, and success bonus $\kappa$.}
\label{tab:hyperparams}
\end{table}

\Cref{tab:construction-settings} lists the data-construction settings.
The construction models are used only offline: after training, \lookagain decides its observation boundaries within its own responses.

\begin{table}[!tp]
\centering\small
\tabsetup[1.12]
\setlength{\tabcolsep}{3pt}
\begin{tabularx}{\columnwidth}{Yr}
\toprule
\headrow \THead{Parameter} & \THead{Value} \\
\midrule
\tgroup{2}{Evidence construction (\pverifier--\padjudicator)}
\quad Model & \constructionmodel \\
\quad Reasoning effort & xhigh \\
\quad Max. output tokens & 40{,}000 \\
\midrule
\tgroup{2}{Plan rendering and normalization}
\quad Model & \renderingmodel \\
\quad Reasoning effort & max \\
\quad Max. output tokens & 20{,}000 \\
\midrule
\tgroup{2}{Context semantic guard}
\quad Model & \renderingmodel \\
\quad Reasoning effort & medium \\
\quad Max. output tokens & 10{,}000 \\
\midrule
\tgroup{2}{Self-refinement}
\quad Model & \qwenmodel \\
\quad Thinking mode & Enabled \\
\quad Temperature & 0.6 \\
\quad Top-$p$ & 0.95 \\
\quad Top-$k$ & 20 \\
\quad Images up to START & 50 \\
\quad Context token limit & 131{,}072 \\
\bottomrule
\end{tabularx}
\caption{Model settings for \btrace construction and self-refinement. Plan rendering and normalization covers the \planrenderer, its guard, and the context normalizer.}
\label{tab:construction-settings}
\end{table}

\section{Design Rationale for Observation-Boundary Learning}
\label{app:proofs}

This appendix formalizes two considerations underlying \cref{sec:obstacles}.
First, supervision derived from future observations can encode information unavailable to the policy when it acts, motivating the pre-execution evidence required by \btrace (\cref{app:info}).
Second, task rewards do not distinguish observation schedules that produce the same execution outcome, motivating an explicit price on model calls and dispatches (\cref{app:invariance}).
We derive the equivalent forms of this reward and their effective prices in \cref{app:prices}.

\subsection{Information dependence and hindsight supervision}
\label{app:info}

Consider an agent with information $I$ at the beginning of a response, unable to receive another screenshot until the response ends.
Suppose two environment states compatible with $I$ occur with conditional probabilities $p$ and $1-p$ and require disjoint sets of valid next operations.
Any policy choosing its next operation from $I$ alone then errs with probability at least $\min(p,1-p)$.
Additional computation cannot resolve information absent from $I$.
Thus, whether a response can safely continue without another observation depends on the information sufficiency formalized by \cref{def:support}.

The same information asymmetry arises when supervision is produced by a teacher with access to future observations.
Let $I\sim D$ be the student's available input, $o^+\sim P(\cdot\mid I)$ a future observation, and $y\sim\pi_T(\cdot\mid I,o^+)$ the teacher's target from a finite set $\mathcal{Y}$ that includes ending the response to observe again.
The student $\pi(\cdot\mid I)$ sees only $I$ and minimizes the population cross-entropy
\[
\mathcal{L}(\pi)
=-\E_{I,o^+,y}\log\pi(y\mid I).
\]

\begin{proposition}[Hindsight marginalization]
\label{prop:hindsight}
Define the teacher's target distribution marginalized over future observations as
\[
\bar p_I(y)
:=\E_{o^+\mid I}
\bigl[\pi_T(y\mid I,o^+)\bigr].
\]
For an unrestricted student policy class, the population cross-entropy minimizer satisfies
\[
\pi^*(y\mid I)=\bar p_I(y).
\]
For a restricted policy class, minimizing cross-entropy is equivalent to minimizing the expected forward KL divergence from $\bar p_I$ to the student policy.
In particular, if $\pi_T(\cdot\mid I,o^+)$ does not depend on $o^+$, then $\bar p_I=\pi_T(\cdot\mid I)$, and the unrestricted minimizer reproduces the teacher.
\end{proposition}

\begin{proof}
Marginalizing the training targets over future observations,
\[
\begin{aligned}
\mathcal{L}(\pi)
&=-\E_I\sum_y\bar p_I(y)\log\pi(y\mid I)\\
&=\mathrm{const}
+\E_I\,D_{\mathrm{KL}}
\bigl(\bar p_I\,\|\,\pi(\cdot\mid I)\bigr).
\end{aligned}
\]
The first two claims follow by minimizing this expression over the respective policy classes, and the last follows from the definition of $\bar p_I$.
\end{proof}

For example, suppose two equally likely future states require different successful continuations.
A teacher observing the future screenshot selects the correct continuation in each state, whereas the student receives the same $I$ in both cases and learns a mixture of the teacher's targets.
Its probability of choosing a successful continuation cannot exceed one half.
This illustrates the imitation gap caused by privileged teacher information \citep{weihs2021advisor,swamy2022unobserved}.

This motivates the positive-supervision criterion of \btrace.
Each continuation must be justified by evidence available at the chunk's START, including the task, interaction history, current screenshot, and justified deterministic effects of preceding actions within the chunk.
Later screenshots may identify dependencies that require retaining an observation boundary, but cannot justify removing one.

\subsection{Why the task reward alone does not price observations}
\label{app:invariance}

Suppose two execution schedules perform the same flattened sequence of GUI operations, with identical timing and environment outcomes, but group those operations into different numbers of model responses.
Both schedules receive the same task score $q$.
More generally, policies inducing the same distribution over executed operations and task outcomes have the same expected task reward.
The task reward therefore provides no explicit preference for removing redundant observation boundaries.

A finite decision budget $\Mmax$ introduces an indirect incentive: merging operations may allow a trajectory to reach a successful terminal state before exhausting its budget.
Task-only RL can consequently learn some batching under a fixed cap, as observed in \cuagym \citep{wang2026cuagym}.
For trajectories within the budget, however, the task reward remains indifferent to the number of observations.
The cost-aware reward of \cref{sec:rl} supplies an explicit learning signal for reducing these unnecessary decisions.

\subsection{Call price, dispatch price, and merges}
\label{app:prices}

The reward of \cref{sec:rl} combines task quality with a credit for merging dispatches into fewer responses and a charge for every dispatch.
Let $q\in[0,1]$ denote the valid task score and $S=\mathbf{1}[q\ge\taus]$ indicate strict success.
Using the episode counters defined in \cref{app:units}, the full reward, with $a,b>0$, is
\begin{equation*}
\Rfull=q+\kappa S+q\,a\,(B-E)-q\,(a+b)\,L.
\tag{\ref{eq:reward}}
\end{equation*}

Here, $B$ counts dispatches beyond the first in each nonempty model response, $E$ counts model calls that dispatch nothing, and $L$ is the total number of dispatches.
At a fixed task score, merging two nonempty responses and appending an additional dispatch to a nonempty response respectively yield
\[
\begin{aligned}
\Delta B&=+1,\ \Delta L=0
&&\Longrightarrow\quad \Delta \Rfull=qa,\\
\Delta B&=+1,\ \Delta L=+1
&&\Longrightarrow\quad \Delta \Rfull=-qb.
\end{aligned}
\]
Thus, for $q>0$, merging earns a positive credit, while adding an unnecessary dispatch incurs a positive net cost.

Every nonempty model call contributes one initial dispatch and its surplus, giving
\[
L=(M-E)+B,\qquad B-E=L-M.
\]
Substituting this identity yields the equivalent reward
\begin{equation*}
\Rfull=q+\kappa S-q\,(aM+bL).
\tag{\ref{eq:effective-prices}}
\end{equation*}
The two forms express the same objective: $a$ is the effective price of each model call, and $b$ is the net price of each dispatch. We call them the call price and the dispatch price.
The subtraction of $E$ in the merge formulation ensures that model calls dispatching no actions still incur the model-call cost.
Reducing redundant observations is therefore rewarded without making additional actions profitable in themselves.

\paragraph{Implementation prices.}
Our implementation computes the reward as
\begin{equation}
\Rfull=q+\kappa S-q\,(\alpha M+\beta L)
  +q\,\gamma\,(B-E),
\label{eq:implementation-prices}
\end{equation}
where $\alpha$ prices model calls, $\beta$ charges each dispatch, and $\gamma$ provides an explicit merge bonus.
Using $B-E=L-M$ gives
\[
a=\alpha+\gamma,\qquad b=\beta-\gamma.
\]
A merge that saves one call gains $q(\alpha+\gamma)=qa$, while an additional dispatch within a nonempty response costs $q(\beta-\gamma)=qb$.
Since the reward depends on these coefficients only through $(a,b)$, we use the call price $a$ and the dispatch price $b$ to define the reward variants.

\paragraph{Reward ablations.}
The ablation in \cref{sec:drivers} compares the task reward $\Rtask=q$ with three priced variants.
The reward $\Rcall$ uses prices $(a,0)$, retaining the full call price but leaving additional dispatches unpenalized at fixed task score and call count, testing the importance of a positive dispatch price.
The reward $\Rdispatch$ uses prices $(\gamma,b)$, retaining the dispatch price but reducing the call price to $\gamma\ll a$, testing the importance of a stronger incentive to save calls.
The full reward uses $(a,b)$ and combines both incentives.

For the main setting, $(\alpha,\beta,\gamma)=(0.0032,\,0.00015,\,0.0001)$, giving $(a,b)=(0.0033,\,0.00005)$ and $(\gamma,b)=(0.0001,\,0.00005)$ (\cref{tab:hyperparams}).
These comparisons vary one effective price at a time, with the strict-success bonus adjusted according to the same rule for each priced reward.
Dispatch counts at evaluation, interpreted alongside call counts and task outcomes, help diagnose padding (\cref{sec:drivers}).

\begin{table*}[!t]
\centering\footnotesize
\tabsetup[1.0]
\setlength{\tabcolsep}{3.2pt}
\begin{tabularx}{\textwidth}{X*{9}{c}}
\toprule
\headrow \THead{System} & \THead{$\SR$\,(\%)} & \THead{$\QR$\,(\%)} & \THead{Calls} & \THead{$\boldsymbol{L}$} & \THead{Chunk\,(\%)} & \THead{Ops/call} & \THead{In\,(K)} & \THead{Out\,(K)} & \THead{USD} \\
\midrule
\tgroup{10}{Main grid (\cref{tab:main})}
\baseagent & \meanstd{48.20}{2.37} & \meanstd{49.73}{2.38} & \meanstd{24.01}{0.52} & \meanstd{25.90}{0.60} & \meanstd{4.19}{0.63} & \meanstd{1.13}{0.04} & \meanstd{759.11}{22.60} & \meanstd{9.00}{0.24} & \meanstd{0.1621}{0.0048} \\
\taskrl & \meanstd{51.16}{0.69} & \meanstd{52.55}{0.57} & \meanstd{21.80}{1.00} & \meanstd{23.28}{1.02} & \meanstd{2.58}{0.32} & \meanstd{1.10}{0.01} & \meanstd{660.32}{42.75} & \meanstd{8.34}{0.40} & \meanstd{0.1418}{0.0090} \\
\costrl & \meanstd{51.80}{1.46} & \meanstd{53.62}{1.57} & \meanstd{22.02}{0.67} & \meanstd{23.43}{0.90} & \meanstd{2.02}{0.28} & \meanstd{1.13}{0.06} & \meanstd{672.64}{27.91} & \meanstd{8.53}{0.29} & \meanstd{0.1445}{0.0059} \\
\originsft & \meanstd{43.95}{2.00} & \meanstd{45.14}{2.05} & \meanstd{20.20}{0.60} & \meanstd{21.80}{0.63} & \meanstd{4.71}{0.21} & \meanstd{1.12}{0.04} & \meanstd{615.32}{26.40} & \meanstd{8.70}{0.28} & \meanstd{0.1336}{0.0056} \\
\originsft{} + $\Rtask$ & \meanstd{50.60}{1.52} & \meanstd{52.19}{1.74} & \meanstd{19.95}{0.29} & \meanstd{21.52}{0.25} & \meanstd{2.78}{0.12} & \meanstd{1.14}{0.04} & \meanstd{582.74}{14.63} & \meanstd{8.25}{0.08} & \meanstd{0.1265}{0.0030} \\
\originsft{} + $\Rfull$ & \meanstd{48.94}{2.31} & \meanstd{50.60}{2.48} & \meanstd{19.07}{0.13} & \meanstd{20.42}{0.27} & \meanstd{2.55}{0.02} & \meanstd{1.15}{0.08} & \meanstd{547.95}{3.77} & \meanstd{7.79}{0.07} & \meanstd{0.1190}{0.0009} \\
\btracesft & \meanstd{47.00}{0.32} & \meanstd{48.55}{0.08} & \meanstd{14.75}{0.34} & \meanstd{27.86}{0.42} & \meanstd{66.67}{2.29} & \meanstd{1.99}{0.05} & \meanstd{349.99}{15.99} & \meanstd{4.32}{0.16} & \meanstd{0.0750}{0.0034} \\
\btracesft{} + $\Rtask$ & \meanstd{55.12}{0.28} & \meanstd{57.00}{0.36} & \meanstd{18.66}{0.68} & \meanstd{24.76}{0.39} & \meanstd{26.36}{0.72} & \meanstd{1.37}{0.07} & \meanstd{504.88}{28.13} & \meanstd{6.21}{0.23} & \meanstd{0.1082}{0.0058} \\
\oursrow \TKey{\lookagaincua} & \meanstd{55.03}{1.42} & \meanstd{57.37}{1.11} & \meanstd{16.49}{0.83} & \meanstd{25.00}{0.41} & \meanstd{39.74}{1.37} & \meanstd{1.63}{0.04} & \meanstd{405.12}{18.00} & \meanstd{5.54}{0.18} & \meanstd{0.0877}{0.0038} \\
\midrule
\tgroup{10}{Self-refinement ablation (\cref{tab:ablations})}
Unrefined SFT targets & \meanstd{36.75}{1.15} & \meanstd{37.50}{1.10} & \meanstd{20.93}{0.45} & \meanstd{27.63}{0.34} & \meanstd{29.53}{1.38} & \meanstd{1.40}{0.03} & \meanstd{563.63}{17.08} & \meanstd{3.41}{0.06} & \meanstd{0.1152}{0.0034} \\
\midrule
\tgroup{10}{Reward variants from \btracesft (\cref{tab:reward-ablation})}
$\Rcall$, $(a,0)$ & \meanstd{54.57}{0.48} & \meanstd{56.32}{0.85} & \meanstd{16.62}{0.32} & \meanstd{24.99}{0.18} & \meanstd{36.03}{0.25} & \meanstd{1.54}{0.05} & \meanstd{425.75}{12.39} & \meanstd{6.09}{0.09} & \meanstd{0.0925}{0.0026} \\
$\Rdispatch$, $(\gamma,b)$ & \meanstd{55.22}{0.85} & \meanstd{57.21}{1.02} & \meanstd{18.29}{0.14} & \meanstd{24.93}{0.34} & \meanstd{27.79}{1.69} & \meanstd{1.51}{0.10} & \meanstd{489.01}{5.37} & \meanstd{6.48}{0.01} & \meanstd{0.1055}{0.0010} \\
$\Rfull$, $(a/2,b/2)$ & \meanstd{55.31}{1.37} & \meanstd{57.40}{1.45} & \meanstd{17.39}{0.68} & \meanstd{24.96}{0.80} & \meanstd{31.21}{1.12} & \meanstd{1.48}{0.06} & \meanstd{417.71}{13.84} & \meanstd{5.85}{0.14} & \meanstd{0.0906}{0.0029} \\
$\Rfull$, $(2a,2b)$ & \meanstd{51.34}{1.84} & \meanstd{53.23}{1.78} & \meanstd{15.93}{0.33} & \meanstd{23.96}{0.21} & \meanstd{32.68}{0.42} & \meanstd{1.55}{0.04} & \meanstd{392.18}{12.86} & \meanstd{5.91}{0.11} & \meanstd{0.0857}{0.0027} \\
$\Rfull$, $(4a,4b)$ & \meanstd{49.31}{0.74} & \meanstd{51.00}{0.89} & \meanstd{15.07}{0.13} & \meanstd{24.97}{0.47} & \meanstd{42.56}{1.32} & \meanstd{1.68}{0.02} & \meanstd{356.55}{4.68} & \meanstd{5.57}{0.05} & \meanstd{0.0782}{0.0010} \\
\midrule
\tgroup{10}{Training-free baselines on \baseagent (\cref{tab:trainfree})}
Definition-1 prompt & \meanstd{49.31}{1.00} & \meanstd{50.61}{0.94} & \meanstd{22.55}{0.50} & \meanstd{24.12}{0.23} & \meanstd{3.45}{0.71} & \meanstd{1.11}{0.04} & \meanstd{711.16}{21.43} & \meanstd{8.73}{0.16} & \meanstd{0.1523}{0.0044} \\
Fixed routines & \meanstd{47.92}{0.96} & \meanstd{49.27}{1.28} &\meanstd{22.78}{0.83} & \meanstd{23.83}{0.83} & \meanstd{4.65}{0.60} & \meanstd{1.10}{0.05} & \meanstd{710.34}{37.62} & \meanstd{5.65}{0.34} & \meanstd{0.1473}{0.0078} \\
\bottomrule
\end{tabularx}
\caption{Mean $\pm$ sample standard deviation over three \osworld evaluation runs for every system. Each configuration is trained once, so the deviations reflect evaluation variability only.}
\label{tab:variability}
\end{table*}

\paragraph{Success bonus.}
For each priced reward, we set the strict-success bonus to the largest charge permitted by the episode caps:
\[
\kappa=\Pmax=a\Mmax+b\Lmax<1.
\]
Writing $P=aM+bL\le \Pmax$, any valid strict success receives
\[
\Rfull=q(1-P)+\Pmax\ge q\ge\taus,
\]
whereas a valid failure receives
\[
\Rfull=q(1-P)<\taus.
\]
Thus, every valid strict success receives a higher reward than any valid failure, while efficiency distinguishes trajectories within the same outcome category.
The bonus is therefore determined by the prices and the caps rather than chosen on its own: it changes whenever the prices change, across the reward variants and the price sweep alike, and it is zero for $\Rtask$, where $a=b=0$.

\section{Additional Results}
\label{app:results}

This appendix complements the main comparisons with four analyses.
It reports the run-to-run variability of every system (\cref{app:variability}), two training-free baselines (\cref{app:baselines}), results by \osworld domain (\cref{app:domains}), and transfer to WebArena-Verified (\cref{app:webarena}).

\subsection{Run-to-run variability}
\label{app:variability}
\Cref{tab:variability} gives the mean and sample standard deviation over the three evaluation runs of every system in the paper.
Each run evaluates the same checkpoint on all 361 tasks with sampled decoding, so the deviations measure evaluation variability.
They do not include variability across training runs, because each configuration is trained once.
The 95\% confidence intervals quoted in the paper are Welch intervals computed from the three runs of each system, and the same restriction applies to them.

The standard deviation of strict success ranges from 0.28 to 2.37 points, so differences of this size, such as those among the four reward variants of \cref{tab:reward-ablation} (54.57\% to 55.22\%), should be read as ties.
The comparisons that support our main claims are larger.
\lookagain gains 6.83 points of strict success over \baseagent (95\% CI $[2.0,11.7]$), and relative to task-reward RL from \btracesft, it makes 2.17 fewer calls per task ($[0.4,3.9]$) and costs \$0.0205 less ($[0.009,0.032]$).
Against \costrl, the most successful system trained without \btrace supervision, \lookagain gains 3.23 points of strict success with an interval that includes zero ($[-0.04,6.50]$), at 39.3\% lower cost.

\subsection{Training-free baselines}
\label{app:baselines}
\begin{table}[!tp]
\centering\small
\tabsetup[1.15]
\setlength{\tabcolsep}{3pt}
\begin{tabularx}{\columnwidth}{X*{5}{c}}
\toprule
\headrow \THead{System} & \THead{$\SR$}\,$\uparrow$ & \THead{Calls}\,$\downarrow$ & \THead{$\boldsymbol{L}$}\,$\downarrow$ & \THead{Chunk}\,$\uparrow$ & \THead{USD}\,$\downarrow$ \\
\midrule
\baseagent & 48.20 & 24.01 & 25.90 & 4.19 & 0.1621 \\
+\,Def.~1 prompt & 49.31 & 22.55 & 24.12 & 3.45 & 0.1523 \\
+\,Fixed routines & 47.92 & 22.78 & 23.83 & 4.65 & 0.1473 \\
\oursrow \TKey{\lookagain} & 55.03 & 16.49 & 25.00 & 39.74 & 0.0877 \\
\bottomrule
\end{tabularx}
\caption{Training-free baselines on \osworld, both applied to \baseagent: the \cref{def:support} prompt and fixed multi-operation routines. $\SR$ and chunk ratio are percentages; all values are means over three evaluation runs.}
\label{tab:trainfree}
\end{table}

We test whether instructions or predefined routines can replace learned boundaries, using two training-free baselines built on \baseagent.
Both follow the evaluation protocol of the main grid, with the same backbone, tasks, decoding settings, episode limits, and token prices.
The \emph{Definition-1 prompt} appends the four conditions of \cref{def:support} to the system prompt and leaves the multi-operation interface unchanged, so the model decides how many operations to issue and where to stop.
It is a more explicit form of the guided prompt of the motivation study (\cref{fig:motivation}(a)).
The \emph{fixed routines} baseline implements the fixed-routine strategy discussed in \cref{sec:related}.
At each call, the model selects either one ordinary action or one of seven predefined routines: click--type, click--type--Enter, click--select-all--type, select-all--copy, select-all--type, type--Enter, and click--select-all--type--Enter.
The executor expands a selected routine into its primitive actions without returning an intermediate screenshot, and a reminder of the routines follows each observation.
An invalid selection consumes one wait action from the episode budget and returns parser feedback at the next call.
For this baseline, the chunk ratio and operations per call count the expanded operations, and cost includes the tokens of the routine instructions and feedback.
\Cref{prompt:def1-suffix,prompt:fixed-routines} give the prompts of both baselines.

Neither baseline makes \baseagent group operations (\cref{tab:trainfree}).
Their chunk ratios (3.45\% with the criterion in the prompt and 4.65\% with routines) remain close to the 4.19\% of \baseagent; both baselines reduce calls and cost by less than 10\%, and their strict success stays within run-to-run variation of \baseagent.
\lookagain exceeds the two baselines by 5.72 and 7.11 points of strict success (95\% CIs $[2.8,8.6]$ and $[4.2,10.0]$) at more than 40\% lower cost.
Together with the RL runs from \baseagent in \cref{tab:main}, these results indicate that stating the criterion, providing routines, or optimizing a reward does not by itself make the base model group operations within our budgets, whereas \btrace supervision does.

\subsection{Results across \osworld domains}
\label{app:domains}
\begin{table}[!tp]
\centering\small
\tabsetup[1.15]
\setlength{\tabcolsep}{4pt}
\begin{tabularx}{\columnwidth}{Xr*{3}{c}}
\toprule
 & & \multicolumn{2}{c}{\THead{$\SR$\,(\%)}\,$\uparrow$} & \\
\cmidrule(lr){3-4}\addlinespace[1.5pt]
\headrow \THead{Domain} & \THead{Tasks} & \THead{\baseagent} & \THead{\lookagain} & \THead{Cost change} \\
\midrule
Chrome & 46 & 64.5 & 68.8 & $-58.1\%$ \\
GIMP & 26 & 62.8 & 66.7 & $-51.0\%$ \\
Calc & 47 & 33.3 & 52.5 & $-44.4\%$ \\
Impress & 47 & 44.0 & 56.0 & $-37.6\%$ \\
Writer & 23 & 50.7 & 59.4 & $-30.2\%$ \\
Multi-app & 93 & 34.4 & 34.4 & $-43.9\%$ \\
OS & 24 & 56.9 & 69.4 & $-65.2\%$ \\
Thunderbird & 15 & 84.4 & 82.2 & $-29.0\%$ \\
VLC & 17 & 43.1 & 51.0 & $-48.2\%$ \\
VS Code & 23 & 62.3 & 66.7 & $-49.8\%$ \\
\midrule
All & 361 & 48.2 & 55.0 & $-45.9\%$ \\
\bottomrule
\end{tabularx}
\caption{Strict success of \baseagent and \lookagaincua by \osworld domain, with the relative change in per-task inference cost. Values are means over three evaluation runs.}
\label{tab:domains}
\end{table}

\Cref{tab:domains} breaks strict success and cost down by \osworld domain for \baseagent and \lookagain.
The 361 tasks span ten domains, from 15 Thunderbird tasks to 93 multi-application tasks.
\lookagain costs less in every domain, by 29.0\% (Thunderbird) to 65.2\% (OS), and is more successful in eight, with the largest gains in Calc (19.2 points), OS (12.5), and Impress (12.0).
Its strict success is unchanged on multi-application tasks, where cost still falls by 43.9\%, and 2.2 points lower in Thunderbird, a difference of one episode out of 45.
Because the domains are small, these per-domain differences are less certain than the aggregate comparison.

\subsection{Transfer to WebArena-Verified}
\label{app:webarena}
\begin{table}[!tp]
\centering\small
\tabsetup[1.0]
\setlength{\tabcolsep}{3pt}
\begin{tabularx}{\columnwidth}{X*{5}{c}}
\toprule
\headrow \THead{System} & \THead{$\SR$}\,$\uparrow$ & \THead{Calls}\,$\downarrow$ & \THead{$\boldsymbol{L}$}\,$\downarrow$ & \THead{Chunk}\,$\uparrow$ & \THead{USD}\,$\downarrow$ \\
\midrule
\baseagent & \meanstd{25.94}{0.84} & \meanstd{23.40}{0.15} & \meanstd{27.47}{0.17} & \meanstd{11.53}{0.11} & \meanstd{0.1469}{0.0011} \\
\oursrow \TKey{\lookagain} & \meanstd{28.31}{0.96} & \meanstd{15.05}{0.27} & \meanstd{29.72}{0.45} & \meanstd{65.66}{2.08} & \meanstd{0.0716}{0.0014} \\
\bottomrule
\end{tabularx}
\caption{Transfer to WebArena-Verified without further training, on its 239 Hard tasks outside the Map site. Mean $\pm$ sample standard deviation over three evaluation runs; $\SR$ and chunk ratio are percentages.}
\label{tab:webarena}
\end{table}

To test whether the learned boundaries transfer beyond the desktop environments used for training and evaluation, we run the same \baseagent and \lookagain checkpoints on WebArena-Verified \citep{hattami2025webarena}, the audited release of WebArena \citep{zhou2024webarena}, without benchmark-specific training.
We use its 258-task Hard subset and exclude the 19 tasks on the Map site, whose data were unavailable to us, leaving 239 tasks.
Both agents act from screenshots only, with the decoding settings, episode limits, and token prices of the \osworld evaluation, and each is run three times.
The official evaluator is binary, so $\QR$ equals $\SR$.

Both the efficiency and the success gains carry over (\cref{tab:webarena}).
\lookagain makes 35.7\% fewer model calls than \baseagent at 51.3\% lower cost, and 65.66\% of its calls execute more than one operation, against 11.53\% for \baseagent.
Input tokens fall by 51.6\%, from 699.23K to 338.17K per task.
Strict success rises from 25.94\% to 28.31\%, a gain of 2.37 points (95\% CI $[0.3,4.4]$ over runs).
As on \osworld, the savings do not come from shorter trajectories: dispatches increase by 8.2\%.

\section{Agent Prompts}
\label{app:prompt-text}

This appendix shows the prompts given to the agents in our experiments.

\Cref{prompt:policy} gives the policy system prompt.
It defines the \texttt{computer\_use} tool and the response format: the model's reasoning (the Thought) in a \texttt{<think>} block, followed by a one-sentence Action and one or more tool calls.
A single response can therefore execute several operations.

\begin{promptpanel}{Policy system prompt}{prompt:policy}
You are a multi-purpose intelligent assistant. Based on my requests, you can use tools to help me complete various tasks.

\promptsec{Tools}
You have access to the computer\_use tool, which lets you use a mouse and keyboard to interact with a computer and take screenshots.
\begin{promptitems}
  \item The tool is an interface to a desktop GUI. You have no access to a terminal or an applications menu, so you must click desktop icons to start applications.
  \item Some applications take time to start or to process actions, so you may need to wait and take successive screenshots to see the results of your actions.
  \item The screen resolution is 1000$\times$1000.
  \item Before moving the cursor to click an element such as an icon, consult a screenshot to determine the element's coordinates.
  \item If a program or link fails to load after you click it, even after waiting, try adjusting the cursor position so that the cursor tip visually falls on the element you want to click.
  \item Click buttons, links, icons, and other elements with the cursor tip at their center, and do not click boxes on their edges unless asked.
\end{promptitems}
\promptnote{JSON schema of the tool's 19 actions and their parameters, the XML tool-call format, and formatting reminders}

\promptsec{Response format}
For a normal UI interaction step, output a response with the following structure:
\begin{lstlisting}[style=promptcode]
<think>
...
</think>

Action: ...
<tool_call>
...
</tool_call>
\end{lstlisting}
Your reasoning goes in the \texttt{<think>} block, and Action is a short imperative describing what to do in the UI. Write one \texttt{<tool\_call>} block per action; a response may contain several.

For a terminal step, either:
\begin{promptitems}
  \item output a final natural-language response without a tool call, or
  \item use a terminal tool call such as call\_user or terminate.
\end{promptitems}
Rules:
\begin{promptitems}
  \item For a non-terminal UI step, keep exactly the order shown above.
  \item Keep the Action to one sentence.
  \item Output nothing after the final tool call.
  \item Use call\_user when you need information or confirmation from the user.
  \item Use terminate to end the task explicitly with a success or failure status.
  \item If the task is infeasible, say so explicitly in your response.
\end{promptitems}
\end{promptpanel}

The motivation study instead runs each agent with its released \osworld prompt (\cref{app:motivation}), and its guided condition appends the same instruction to all three prompts (\cref{prompt:guided}).

\begin{promptpanel}{Guided instruction (motivation study)}{prompt:guided}
This instruction overrides any limit of one tool call or one operation per response in the original prompt. You may issue several consecutive complete GUI operations in one response, but only when the information already available is sufficient to choose every operation and its material parameters. End the response as soon as the next operation, or a claim that the task is complete, would require new information. There is no minimum number of operations. Keep the original tool schema and serialization format.
\end{promptpanel}

Both training-free baselines (\cref{app:baselines}) run \baseagent with a modified policy system prompt.
The Definition-1 baseline keeps the multi-call response format and appends \cref{prompt:def1-suffix}, which states the evidence of \cref{eq:evidence} and the four conditions of \cref{def:support} as instructions.
The fixed-routine baseline instead replaces this format with \cref{prompt:fixed-routines}, under which each response contains exactly one tool call that selects either one of seven routines or one ordinary action.
A short reminder of the routines, not shown here, follows each observation.

\begin{promptpanel}{Definition-1 prompt suffix}{prompt:def1-suffix}
\promptsec{Observation boundaries and multi-operation execution}
Complete the task efficiently by avoiding unnecessary observations and model calls. When the information already available determines several consecutive GUI operations, execute them together in one response instead of stopping after each one.

The available evidence consists of:
\begin{promptitems}
  \item the task instruction;
  \item the interaction history observed so far;
  \item the current screenshot (START);
  \item deterministic effects of earlier operations in the same response that the information above justifies.
\end{promptitems}
Before adding an operation to a multi-operation response, check that it meets the following four conditions, all judged from the same START:
\begin{promptsteps}[label={\color{TblNavy}(\roman*)}, leftmargin=1.75em]
  \item \emph{Task relevance and grounding:} the operation advances the task, and the available evidence supports its exact target, values, and material parameters.
  \item \emph{Preconditions:} the preconditions of the operation, such as focus, selection, and application state, hold after the preceding operations.
  \item \emph{Independence from unobserved feedback:} the same operation with the same parameters remains appropriate under every plausible task-relevant outcome of the preceding operations. Being executable is not enough.
  \item \emph{Preservation of necessary information:} the operation does not read, cover, replace, or discard an unobserved intermediate result that the task still needs.
\end{promptsteps}
Keep grouping useful operations while all four conditions hold. If any condition cannot be established, end the response before that operation to obtain the next observation.

For example, clicking a visible text field and typing a known value can be grouped when the click reliably gives the field keyboard focus. After submitting a search, however, observe the results before selecting an item whose identity or position is not yet known.

There is no minimum chunk length: a single operation is appropriate when intermediate feedback is needed. Do not claim that the task is complete without sufficient evidence.

Follow the existing tool schema and response format exactly.
\end{promptpanel}

\begin{promptpanel}{Fixed-routine prompt}{prompt:fixed-routines}
\promptsec{Fixed-routine macros: choose one routine or one ordinary action}
Use the seven fixed routines below to carry out common operation sequences without an unnecessary screenshot and model call between their operations. Before each reply, check whether the next operations you plan are safe and match a routine. If they do, select that routine with action=macro instead of splitting it across turns, and choose the longest matching routine whose operations are all justified by the current screenshot. Use a single ordinary action only when no routine fits or an intermediate observation is needed. Never guess an unseen outcome inside a routine.

A routine performs all of its listed operations. In particular, every Click* routine first clicks its target input to focus it, so the input need not have focus beforehand. Do not issue a separate click, Ctrl+A, or typing action to prepare for a routine that already contains that operation. For a visible editable input whose requested text is known, choose ClickType or ClickSelectAllType directly, or the corresponding Submit routine when Enter is appropriate. For an input that already has focus and a known query to submit, TypeSubmit by itself is the next selection. Fall back to an ordinary action to reveal an unknown menu, wait for a page, or take any other step whose outcome must be observed before the next operation can be chosen.

Each reply must contain exactly one computer\_use tool call. This call may select one of the following macros, which the executor expands into existing actions:
\begin{promptitems}
  \item ClickType(coordinate, text): click the input, then type the text.
  \item ClickTypeSubmit(coordinate, text): click the input, type the text, then press Enter.
  \item ClickSelectAllType(coordinate, text): click the input, press Ctrl+A, then type the text.
  \item SelectAllCopy(): press Ctrl+A, then Ctrl+C, in the focused field or document.
  \item SelectAllReplace(text): press Ctrl+A, then type the text, in the focused field or document.
  \item TypeSubmit(text): type the text into the focused input, then press Enter.
  \item ClickSelectAllTypeSubmit(coordinate, text): click the input, press Ctrl+A, type the text, then press Enter.
\end{promptitems}
Give coordinate only for routines that click, as [x, y] on a 0--1000 scale, and text only for routines that type. The text is typed literally; it is not a program to run or a JSON-encoded string. Do not add keys or other parameters to a macro. An expanded routine counts against the ordinary action budget and neither declares success nor ends the task; observe its result on the next turn.

\promptnote{XML examples of the seven macros and of an ordinary action}

An ordinary fallback uses the action's original name and parameters in exactly one tool call; it executes only that action and is never converted into a routine. \promptomit{} To finish the task, issue one explicit terminate call with status=success or status=failure. Never emit several tool calls, several routines, or any text after the tool call.
\end{promptpanel}

\end{document}